\documentclass[10pt,twocolumn,letterpaper]{article}

\usepackage[pagenumbers]{cvpr} % arXiv version
\usepackage{cuted}
\usepackage{caption}
\usepackage{graphicx}
\usepackage{amsmath,amssymb,mathtools}
\usepackage{booktabs,multirow,tabularx,array}
\usepackage[table]{xcolor}
\usepackage{xspace}
\usepackage{pifont}
\usepackage{bm}
\usepackage{microtype}
\usepackage[normalem]{ulem}
\usepackage{enumitem}

\definecolor{cviolet}{HTML}{6B4FBB}
\definecolor{cvioletd}{HTML}{4A2F96}
\definecolor{cvioletl}{HTML}{F1EDFB}
\definecolor{cslate}{HTML}{4F79A8}
\definecolor{cslatel}{HTML}{EEF3F9}
\definecolor{camber}{HTML}{E5862B}
\definecolor{cteal}{HTML}{1E9C8C}
\definecolor{cred}{HTML}{D0504F}
\definecolor{cgray}{HTML}{5B6270}
\definecolor{chead}{HTML}{F3F4F6}

\newcommand{\secrow}[2]{\rowcolor{cslatel}\multicolumn{#1}{@{}l}{\textit{#2}}\\}
\newcommand{\oursrow}{\rowcolor{cvioletl}}
\newcommand{\headrow}{\rowcolor{chead}}
\newcommand{\up}[1]{\,{\color{cviolet}\scriptsize$\uparrow$#1}}
\newcommand{\dn}[1]{\,{\color{cred}\scriptsize$\downarrow$#1}}
\newcommand{\same}{\,{\color{cgray}\scriptsize$\pm$0}}

\newcommand{\second}[1]{\uline{#1}}

\newcommand{\method}{CUE-VLA\xspace}
\newcommand{\turbo}{TurboVLA\xspace}
\newcommand{\gate}{EventK8\xspace}
\newcommand{\robotwin}{RoboTwin~2.0\xspace}

\newcommand{\cB}{\mathcal{B}}
\newcommand{\cE}{\mathcal{E}}
\newcommand{\cI}{\mathcal{I}}
\newcommand{\cL}{\mathcal{L}}
\newcommand{\cT}{\mathcal{T}}
\newcommand{\cA}{\mathcal{A}}
\newcommand{\cG}{\mathcal{G}}

\renewcommand{\paragraph}[1]{\vspace{2pt}\noindent\textbf{#1}\enspace}

\definecolor{cvprblue}{rgb}{0.21,0.49,0.74}
\usepackage[pagebackref,breaklinks,colorlinks,allcolors=cvprblue]{hyperref}
\usepackage[capitalize,nameinlink]{cleveref}
\crefname{section}{Sec.}{Secs.}
\crefname{table}{Tab.}{Tabs.}
\crefname{figure}{Fig.}{Figs.}
\crefname{equation}{Eq.}{Eqs.}

\def\confName{CVPR}
\def\confYear{2027}

\title{CUE-VLA: Adaptive Reuse and Grounded Refinement\\for Efficient and Reliable Manipulation}

\author{Yi An$^{1}$ \quad Ziling Zhang$^{1}$ \quad Zijue He$^{1}$ \quad Jingtang Zhou$^{1}$\\
Yujia SUN$^{2}$ \quad Qing Gao$^{3}$ \quad Zhaojie Ju$^{1,*}$\\[3pt]
\small $^{1}$College of Biomedical Engineering and Instrument Science, Zhejiang University\\
\small $^{2}$Wuhan Zhidongli Robotics Co., Ltd., Wuhan, China\\
\small $^{3}$School of Electronics and Communication Engineering, Sun Yat-sen University, Shenzhen, China\\
\small $^{*}$Corresponding author: Zhaojie Ju \quad Yi An: \texttt{anyi@zju.edu.cn}}

\newcommand{\main}[1]{Sec.~\ref*{#1} of the main paper}
\newcommand{\maineq}[1]{Eq.~(\ref*{#1}) of the main paper}
\newcommand{\maintab}[1]{Tab.~\ref*{#1} of the main paper}
\newcommand{\mainfig}[1]{Fig.~\ref*{#1} of the main paper}
\begin{document}
\maketitle
\begin{figure*}[t]
\centering
\includegraphics[width=\linewidth]{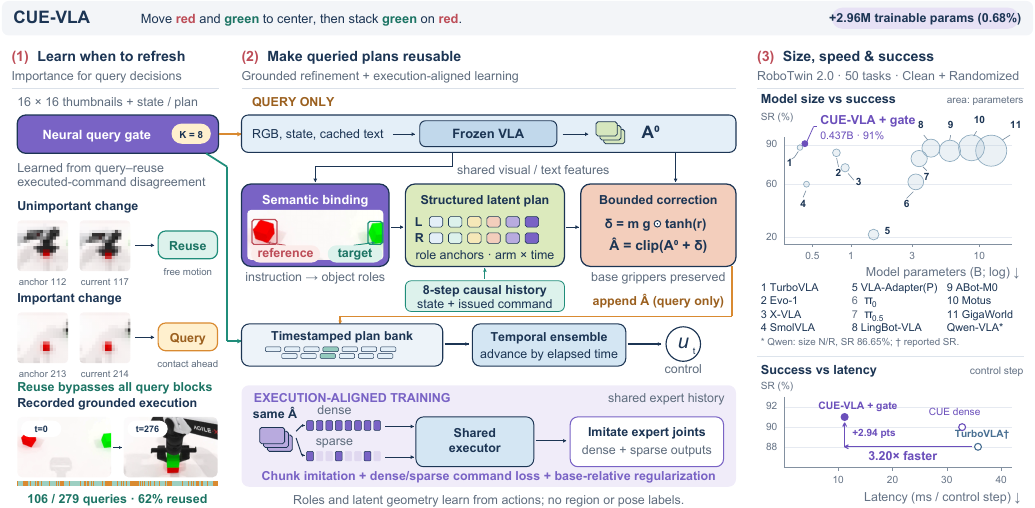}
\vspace{-2mm}
\captionsetup{hypcap=false}
\caption{\textbf{\method couples learned query scheduling with grounded, reusable action plans.}
\textbf{(1)}~A neural gate uses $16\!\times\!16$ thumbnails, state, and plan context to decide when to refresh, with a maximum query gap of eight steps; reuse bypasses all query blocks.
\textbf{(2)}~Target--reference binding, structured latent plans, and causal execution history guide bounded corrections to frozen-VLA predictions.
Timestamped plans are temporally ensembled, while dense/sparse replay supervises executed joint commands without region or pose labels.
\textbf{(3)}~Success is compared against model size and control-step latency.
With 2.96M additional trainable parameters, \method achieves 91.00\% success and 11.18\,ms per control step on RoboTwin~2.0 (3.20$\times$ faster than dense \turbo).}
\captionsetup{hypcap=true}
\label{fig:teaser}
\end{figure*}

\begin{abstract}
Compact vision--language--action (VLA) policies reduce the cost of a query, but efficient manipulation also requires predictions that remain useful between queries and respond to the intended object.
We present \textbf{\method}, a lightweight framework that couples adaptive query reuse with grounded refinement of a frozen policy.
Explicit target--reference binding, geometry-structured latent plans, and short execution history guide bounded action corrections learned from action losses.
A skipped-query curriculum supervises the commands produced by dense and sparse temporal ensembling, rather than only individual action chunks.
A neural query gate learns from query--reuse command disagreement and bypasses the complete image-conditioned policy when reusing retained plans.
Adding only \textbf{2.96M} trainable parameters (0.68\%), \method achieves \textbf{91.00\%} average success across all 50 \robotwin tasks (+2.94 points over \turbo) while reducing control-step latency from 35.74\,ms to \textbf{11.18\,ms} (\textbf{3.20$\times$} faster), and raises counterfactual target-switch completion from 0/30 to \textbf{26/30} on LIBERO-Object.
Code is available at {\def\UrlBreaks{\do\/}\def\UrlBigBreaks{}\url{https://github.com/chelseaalex/CUEVLA}}.
\end{abstract}

\section{Introduction}
\label{sec:intro}

Vision--language--action (VLA) policies translate observations and natural-language instructions into robot actions~\cite{kim2024openvla,black2024pi0}.
Compact architectures such as SmolVLA, VLA-Adapter, and \turbo reduce the parameter and inference costs of this interface~\cite{shukor2025smolvla,wang2025vlaadapter,xie2026turbovla}.
Yet a fast policy query is only one part of efficient control.
Action-chunking policies predict multiple future commands at once~\cite{zhao2023act,chi2023diffusion}; repeatedly recomputing similar chunks wastes computation, while blindly extending their execution can propagate an outdated or incorrectly grounded plan.
The central question is therefore \emph{how to make previous predictions useful for longer without weakening instruction-conditioned behavior}.

This question couples semantic grounding and temporal execution.
A retained plan must first refer to the right object.
In a controlled LIBERO-Object diagnostic, we change only the target instruction while keeping the initial state and RGB observations identical.
Across 30 scene pairs, the original compact policy still makes its first grasp toward the original target in every case (\cref{sec:diagnostic}).
A plausible grasp is thus not sufficient evidence that the policy follows the requested target.
These results directly motivate explicit instruction--object binding and align with prior counterfactual evaluations of visually dominated VLA behavior~\cite{fang2026counterfactual,zhou2025liberopro}.

A correctly grounded plan must also remain appropriate as execution progresses.
Large image changes can arise from predictable robot motion, whereas a small target displacement can require a new command (\cref{fig:teaser}).
Moreover, sparse querying changes the action that is actually executed: later offsets of cached chunks are combined with predictions made at other times.
Optimizing an isolated chunk is therefore not equivalent to optimizing the command obtained after temporal ensembling.
A scheduler alone cannot correct an initially wrong target, and a refiner trained only for fresh observations need not produce plans that remain effective during reuse.

We introduce \textbf{\method}, which connects these issues through a shared \emph{executed-command} interface.
On queried steps, explicit language-conditioned target and reference roles select the relevant visual evidence.
An ordered arm--time latent plan and a short state--command history then condition bounded residuals on the frozen base action.
The plan uses a geometric parameterization as an inductive bias, while all binding and refinement modules learn through action losses rather than direct region or pose supervision.
The refiner uses features already computed by the backbone and adds no independent perception pass.
This design preserves the pretrained controller while giving the adapter a direct mechanism for changing what the robot acts on and how it approaches the requested relation.

To train retained predictions for their subsequent use, we replay the same corrected chunks under dense and sparse query masks and supervise the resulting temporally ensembled commands.
Both streams use the same expert-conditioned history during training; only the accepted chunks and their composition differ.
Base-relative regret at the chunk and executed-command levels, together with residual shrinkage, discourages harmful or unnecessary deviations from pretrained behavior.
After fixing the action policy, a lightweight neural gate learns whether refreshing would change the executed command, using current and anchor thumbnails together with state and plan summaries.
Its maximum query gap is eight steps, but the decision to refresh earlier is learned.
A reused step bypasses visual encoding, fusion, action decoding, and refinement while the timestamped executor continues to issue commands.

At 0.437B parameters, \method achieves 91.00\% average success across all 50 \robotwin tasks---surpassing \turbo by 2.94 points, other lightweight VLAs ($\leq\!1.5$B) such as Evo-1, X-VLA, and SmolVLA by 6.9--30.6 points, and foundation policies up to 12.4B---at 11.18\,ms per control step (3.20$\times$ faster than dense \turbo).
In the counterfactual target-switch diagnostic, \method preserves 30/30 original completions while raising switched-target completion from 0/30 to 26/30.
Our contributions are:
\begin{itemize}[leftmargin=*,itemsep=1pt,topsep=2pt]
\item \textbf{Grounded refinement for reusable actions.} Language-conditioned object roles, geometry-structured latent plans, and local execution history produce action-trained bounded corrections to a frozen compact policy, adding only 2.96M trainable parameters.
\item \textbf{Execution-aligned learning and neural query reuse.} Dense/sparse command supervision trains retained plans for temporal ensembling, while an execution-disagreement gate decides when a full policy refresh is useful.
\item \textbf{Evidence linking language response, success, and efficiency.} Benchmark comparisons, controlled ablations, and an instruction-only intervention show how the combined framework improves manipulation while reducing repeated inference.
\end{itemize}

\section{Related Work}
\label{sec:related}

\paragraph{Efficient VLA policies.}
TinyVLA, SmolVLA, VLA-Adapter, and Evo-1 reduce model scale or improve the action interface~\cite{wen2024tinyvla,shukor2025smolvla,wang2025vlaadapter,lin2026evo1}.
\turbo and DEM further decouple vision, language, and action~\cite{xie2026turbovla,sun2026dem}.
VLA-Cache and EfficientVLA reduce redundant computation within a policy invocation~\cite{xu2025vlacache,yang2025efficientvla}.
Our focus is complementary: whether the \emph{entire image-conditioned query} is necessary, and how to train its predictions to remain useful when queries are skipped.
Unlike feature caching alone, reuse bypasses both the base policy and the refiner.

\paragraph{Adaptive computation and action chunks.}
ACT and Diffusion Policy generate action sequences with temporal ensembling or receding-horizon execution~\cite{zhao2023act,chi2023diffusion}.
Real-time chunking overlaps inference and control, Adaptive Action Chunking adjusts the horizon using action entropy, and AC2-VLA adapts computation using action context~\cite{black2025rtc,liang2026aac,yu2026ac2vla}.
\method instead trains a query gate from the difference between commands produced by refreshing and retaining the same chunk bank.
Its corrected plans are supervised after the executor combines them, explicitly accounting for the change in command composition caused by sparse queries.

\paragraph{Grounding and corrective control.}
CLIPort separates semantic and spatial reasoning, while DreamVLA augments action prediction with learned world knowledge~\cite{shridhar2021cliport,zhang2025dreamvla}.
Counterfactual VLA evaluations expose failures to respond to instruction changes~\cite{fang2026counterfactual,zhou2025liberopro}.
Residual policy learning preserves an existing controller through additive corrections~\cite{silver2018residual}.
\method connects explicit target--reference binding to bounded corrections of a frozen compact policy, learning both the binding and geometry-structured latent features through action losses for fresh and reused execution.
Our instruction-switch diagnostic tests closed-loop target adaptation separately from the response of an intermediate grounding head.

\section{Method}
\label{sec:method}

\begin{figure*}[t]
  \centering
  \includegraphics[width=\linewidth]{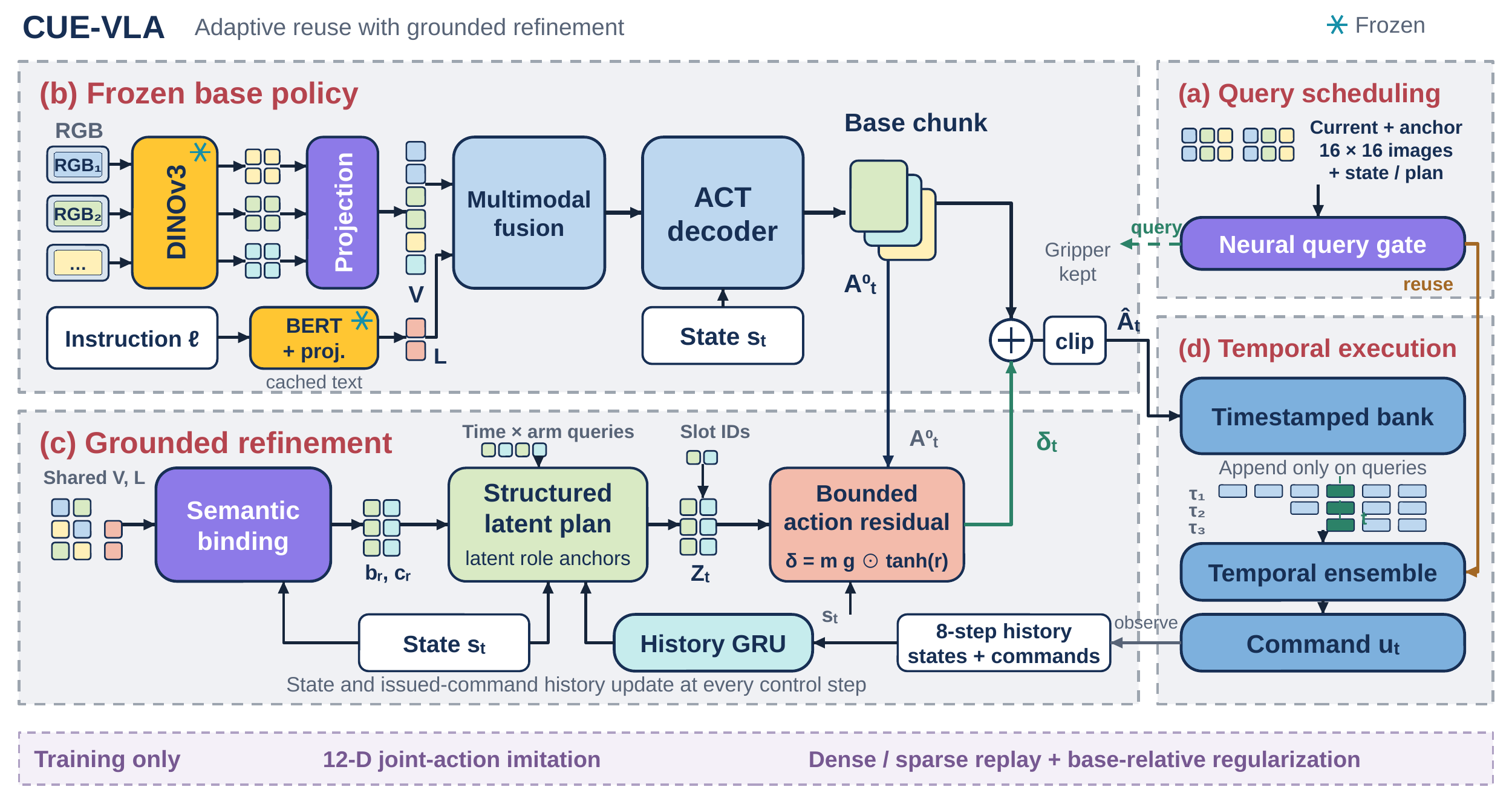}
  \vspace{-5mm}
  \caption{\textbf{Overview of \method.}
  \textbf{(a)}~Query scheduling selects a full policy update or reuse. The learned execution-aware query gate compares 16$\times$16 current and anchor thumbnails with state/command and bank summaries; $K{=}8$ limits reuse.
  \textbf{(b)}~Queries run the frozen visual encoder, fusion module, and ACT decoder with cached instruction features to produce $A_t^0$.
  \textbf{(c)}~Semantic binding, geometry-structured latent plans, and causal history condition a bounded residual; grippers retain their base predictions.
  \textbf{(d)}~Only queried chunks enter the timestamped bank. Temporal ensembling produces the control command, while state--command history updates at every step.
  Reuse bypasses (b) and (c). Adapter training uses joint-action imitation, dense/sparse command errors, and base-relative regularization; intermediate binding and geometry receive no direct labels.}
  \label{fig:overview}
  \vspace{-2mm}
\end{figure*}

Reducing query frequency makes control depend on predictions formed from earlier observations.
\method handles this dependence in three stages: cache and selectively refresh the frozen policy (\cref{sec:query}); ground each new plan in the instruction and refine it conservatively (\cref{sec:refinement}); and train the refinement against the commands produced when those plans are reused (\cref{sec:execution}).
The timestamped executor is shared by runtime control and training replay.
Single-arm and bimanual policies use the same formulation with one or two arm streams, respectively.

\subsection{Compact Policy and Selective Query Reuse}
\label{sec:query}

\paragraph{Cache the instruction, refresh the plan.}
The base policy combines independent BERT~\cite{devlin2019bert} and DINOv3~\cite{simeoni2025dinov3} encoders, lightweight multimodal fusion, and an ACT decoder~\cite{zhao2023act,xie2026turbovla}.
At query time $t$, it predicts a horizon-$H$ chunk $A_t^0=\pi_\psi(E_v(I_t),L,s_t)$ from images $I_t$, state $s_t$, and instruction tokens $L=E_\ell(\ell)$.
We freeze the base and cache the image-independent BERT outputs and masks for each unchanged instruction.
Image-dependent fusion and action prediction run only on full queries.
The refiner shares the projected encoder features, avoiding an additional perception pass.

\paragraph{Query gate.}
Let $\cB_t^-$ contain the unexpired chunks committed before the current decision.
Reuse is restricted to the same instruction; a new episode or instruction starts a new bank.
Predictable motion can continue on these chunks even when many pixels change, whereas a small object displacement can alter the required command.
We therefore train a lightweight gate on the \emph{execution consequence} of refreshing.
With $\tau_t$ the preceding actual query, $\cT$ produces a $16\!\times\!16$ thumbnail per camera.
Current and anchor thumbnails are concatenated with state and command changes, the cached command candidate, plan age, and bank consistency, summarized by $\xi_t$.
For a valid bank,
\begin{equation}
\begin{aligned}
x_t &= \big[\operatorname{vec}(\cT(I_t));\,\operatorname{vec}(\cT(I_{\tau_t}));\,\xi_t\big],\\
p_t &= \sigma\big(g_\omega(x_t)\big),\qquad q_t=\mathbf{1}[p_t\geq\vartheta].
\end{aligned}
\label{eq:query}
\end{equation}

\paragraph{Policy-matched supervision.}
For gate supervision, query and skip command sequences start from the same $\cB_t^-$.
The skip branch keeps the bank unchanged, whereas the query branch appends a fresh corrected chunk from the policy used at deployment.
Both branches run the executor of \cref{sec:execution} over a lookahead covered by existing plans, without further queries.
The binary label is positive when the continuous-command deviation exceeds the task tolerance or a gripper state differs.
Fresh computations supply labels only during training; at runtime the decision uses only $x_t$.

\paragraph{Runtime.}
A real query appends one corrected chunk, yielding $\cB_t^+$; skipping leaves the bank unchanged, and the anchor advances only on actual queries.
Initialization, absent action support, or reaching the maximum reuse interval $K{=}8$ forces a query; thus the neural decision in Eq.~\eqref{eq:query} applies whenever reuse is otherwise valid.
On skipped steps, vision, fusion, ACT, and refinement are bypassed, while state observations and issued commands continue to be recorded, and the executor advances through cached predictions at the control rate.

\subsection{Semantic Binding and Base-Conditioned Refinement}
\label{sec:refinement}

\paragraph{Why explicit grounding.}
Reuse cannot repair a plan that already refers to the wrong object.
Our instruction-only diagnostic shows that the evaluated base can preserve its original target despite a changed request (\cref{sec:diagnostic}).
We therefore make the association explicit: the \emph{target} is the manipulated object, and the \emph{reference} specifies its requested relation.
Learned queries first extract these roles from projected instruction tokens $\bar L$, then bind each role to projected visual tokens $\bar V_t$:
\begin{equation}
\begin{aligned}
R &= \operatorname{Attn}(Q_{\rm role},\bar L,\bar L),\\
P_{t,rj} &= \operatorname{softmax}_{j}\!\Big(\tfrac{(W_rR_r)^\top W_v\bar V_{t,j}}{\sqrt D}\Big),\\
b_{t,r} &= \operatorname{LN}\!\Big(R_r+\textstyle\sum_jP_{t,rj}W_{\rm val}\bar V_{t,j}\Big),
\end{aligned}
\label{eq:binding}
\end{equation}
where $r\in\{\mathrm{tgt},\mathrm{ref}\}$ indexes object roles and $D$ is the interaction width.
Role-indexed attention provides a direct path from the requested object to the correction and is trained end-to-end through the action objective in \cref{sec:execution}, requiring no region annotations.
Object roles remain distinct from arm identities.

\paragraph{Structure the latent plan with roles, time, and arms.}
Object binding specifies the relevant evidence; local history and an ordered plan represent how that evidence should affect the correction.
A GRU re-encodes an eight-step window of state, previous command, and relative time at every invocation, without carrying hidden state between windows.
The plan decoder attends to the role features, history, and current state.
Time and arm queries distinguish future offsets and manipulators.
For offset $h$ and arm $b$, learned three-dimensional role anchors $\widetilde c_{t,r}$ enter a translation-like latent:
\begin{equation}
\begin{aligned}
\widehat p_{t,h,b} &= p^{\rm local}_{t,h,b}+\textstyle\sum_r\operatorname{softmax}(a_{t,h,b})_r\,\widetilde c_{t,r},\\
Z_{t,h,b} &= f_{\rm pose}\big([\widehat p_{t,h,b};\,\widehat r^{(6)}_{t,h,b};\,\widehat g_{t,h,b}]\big)+e_h^{\rm slot}+e_b^{\rm slot}.
\end{aligned}
\label{eq:geometry}
\end{equation}
A learned reference gate modulates its anchor; the plan also contains an orthonormalized six-dimensional orientation-like feature and a scalar interaction feature.
Learned end-to-end from action losses, this SE(3)-inspired parameterization supplies a structured inductive bias for refinement without requiring 3D pose or center annotations.
Slot embeddings preserve time and arm identity after feature projection and are distinct from the decoder-query embeddings.
Single-arm and bimanual variants use one and two identity-tagged streams, respectively.

\paragraph{Preserve the base through bounded corrections.}
The role-conditioned latent plan supplies corrective evidence while the pretrained policy retains responsibility for the underlying action prediction.
For $M\in\{1,2\}$ arms, the residual head conditions on the ordered features, current state, and frozen base action:
\begin{equation}
\begin{aligned}
f_{t,h} &= \big[Z_{t,h,1};\ldots;Z_{t,h,M};\,f_s(s_t);\,A^0_{t,h}\big],\\
\delta_{t,h} &= m\,\operatorname{Broadcast}_{\cA_c}\!\big(g_\theta(f_{t,h})\big)\odot\tanh\big(f_{\rm corr}(f_{t,h})\big),\\
\widehat A_{t,h,\cA_c} &= \operatorname{clip}\big(A^0_{t,h,\cA_c}+\delta_{t,h},\,-1,\,1\big).
\end{aligned}
\label{eq:residual}
\end{equation}
Each gate in $g_\theta\in[0,1]^M$ scales the joint channels $\cA_c$ of its arm, and $m$ bounds the additive residual before output clipping.
In the bimanual main experiments, $\cA_c$ contains 12 joint coordinates; the two gripper channels are unchanged from the base chunk.
The output layer of the correction is zero-initialized, so training starts exactly from the base policy.
Conditioning on $A^0$ lets the head learn local adjustments of a pretrained plan from object evidence and execution history.
The amplitude gate $g_\theta$ controls the size of the correction independently of the scheduler's query decision.
Grippers receive no direct residual, and the corrected chunk is computed only at a query and then stored for reuse.

\subsection{Sparse Temporal Ensembling and Execution-Aligned Training}
\label{sec:execution}

\paragraph{The executed command is the training target.}
A corrected chunk is useful only through the commands it contributes during its lifetime.
Temporal ensembling combines overlapping predictions for the same control time~\cite{zhao2023act}; under irregular queries, these predictions have different ages.
We retain the base executor and expose this composition explicitly to training.
For the committed bank $\cB_t^+$, let $\cI_t$ index its unexpired query timestamps.
The executor computes
\begin{equation}
\begin{aligned}
\cI_t &= \{\tau:(\tau,\widehat A_\tau)\in\cB_t^+,\ 0\leq t-\tau<H\},\\
v_\tau(t) &= \operatorname{denorm}\big(\widehat A_\tau[t-\tau]\big),\\
w_\tau(t) &= \operatorname{softmax}_{\tau\in\cI_t}\!\big(\alpha\cos(v_\tau(t),v_{\tau^*}(t))\big),\\
u_t &= \cE(\cB_t^+,t)=\cG\Big(\textstyle\sum_{\tau\in\cI_t}w_\tau(t)\,v_\tau(t)\Big),
\end{aligned}
\label{eq:execution}
\end{equation}
where $\tau^*$ is the latest valid query.
We retain the base executor's cosine weighting; task-specific denormalization and $\cG$ handle action units and grippers.
Each chunk advances by its physical offset $t-\tau$, independently of how many queries were skipped; new queries retain valid history, and skipped steps add no duplicate chunks.

\paragraph{Shared expert history, distinct execution masks.}
During training, the history window is
\begin{equation}
\mathcal H_t^*=\big\{[s_i;\,a^*_{i-1};\,\Delta_{i,t}]\big\}_{i=t-7}^{t},
\qquad h_t=\operatorname{GRU}(\mathcal H_t^*).
\label{eq:history}
\end{equation}
Here $\Delta_{i,t}$ is the relative-time feature. Each bimanual entry has 14 state, 14 previous-action, and one relative-time dimension.
Dense and sparse replay \emph{share this expert history and the same predicted chunks}.
Starting from empty banks, dense replay accepts every chunk and sparse replay applies a curriculum of query masks.
Both use only accepted chunks from the current or earlier times, and their generated commands are supervised after ensembling without feeding back into the GRU.
Conditioning both streams on the shared expert history isolates temporal-ensembling discrepancies offline without costly environment rollouts or recurrent unrolling instability.
At deployment, each rollout maintains its own window, replacing $a^*_{i-1}$ with the previously issued ensembled command $u_{i-1}$.

\paragraph{Imitation at the chunk and command levels.}
The complete adapter objective uses only the 12 joint-action dimensions; the two gripper channels are excluded from every loss.
For a joint-action vector, $\operatorname{MAE}_{12}(x,y)=\frac1{12}\sum_{j\in\cA_c}|x_j-y_j|$.
Let $e=\operatorname{MAE}_{12}(\widehat a,a^*)$ and $e^0=\operatorname{MAE}_{12}(a^0,a^*)$ be corrected and frozen-base errors at a valid future offset.
Let $c^d,c^s,c^{0d}$ denote corrected dense, corrected sparse, and frozen-base dense ensemble commands in normalized joint coordinates, respectively, and define
\begin{equation}
\begin{aligned}
E_d&=\operatorname{MAE}_{12}(c^d,a_t^*),\quad E_s=\operatorname{MAE}_{12}(c^s,a_t^*),\\
E_{0d}&=\operatorname{MAE}_{12}(c^{0d},a_t^*),\\
\cL_{\rm BC}&=\langle e\rangle_{\rm chunk},\qquad
\cL_{\rm exec}=\Big\langle\tfrac12(E_d+E_s)\Big\rangle_{\rm exec}.
\end{aligned}
\label{eq:targets}
\end{equation}
The chunk reduction averages valid future offsets first, then valid control steps within each clip, then clips; the execution reduction averages valid control steps and then clips.
Thus padded future positions do not contribute, and clips are not weighted by their number of valid entries.
Ensembling occurs in the original action units before commands are renormalized for the loss.
While $\cL_{\rm BC}$ fits individual predictions, $\cL_{\rm exec}$ fits their composition under both query masks.

\paragraph{Regularize against the frozen base.}
A useful correction should reduce action error without introducing unnecessary changes.
We apply a hinge to the \emph{difference of channel-averaged errors}, and penalize the realized joint correction:
\begin{equation}
\begin{aligned}
\cL_{\rm regret}&=\big\langle[e-e^0]_+\big\rangle_{\rm chunk},\\
\cL_{\rm shrink}&=\big\langle\operatorname{MAE}_{12}(\widehat a,a^0)\big\rangle_{\rm chunk}.
\end{aligned}
\label{eq:regularization}
\end{equation}
To regularize commands as well as chunks, both execution streams are compared with the frozen base under \emph{dense} querying:
\begin{equation}
\cL_{\rm xreg}=\big\langle[E_d-E_{0d}]_+ + [E_s-E_{0d}]_+\big\rangle_{\rm exec}.
\label{eq:execution_regret}
\end{equation}
Here $[z]_+=\max(z,0)$ is applied \emph{after} the 12-channel MAE, not separately to coordinate errors.
The two execution-regret terms are summed, not averaged.
The full adapter loss is
\begin{equation}
\begin{aligned}
\cL={}&\cL_{\rm BC}+\lambda_{\rm exec}\cL_{\rm exec}+\lambda_{\rm regret}\cL_{\rm regret}\\
&+\lambda_{\rm shrink}\cL_{\rm shrink}+\lambda_{\rm xreg}\cL_{\rm xreg}.
\end{aligned}
\label{eq:objective}
\end{equation}
We set $\lambda_{\rm exec}=0.5$, $\lambda_{\rm regret}=0.5$, $\lambda_{\rm shrink}=0.1$, and $\lambda_{\rm xreg}=0.25$, so that dense and sparse command imitation and their corresponding execution-regret hinges are weighted equally ($0.25$ each).

\begin{table*}[t]
\centering
\small
\setlength{\tabcolsep}{5pt}
\caption{\textbf{RoboTwin~2.0 manipulation success.}
Clean and Randomized scores are task-averaged percentages (100 rollouts per task and setting for \method).
Rel.\ Size uses \method's 436,997,863 parameters (0.437B) as $1.00\times$; \turbo uses its local count of 434,036,269 (0.434B).
\gate denotes our event-triggered neural query gate with maximum horizon $K{=}8$.}
\label{tab:main}
\vspace{-2mm}
\begin{tabular*}{\textwidth}{@{\extracolsep{\fill}}lccccc@{}}
\toprule
\headrow
Method & Params (B) & Rel.\ Size & Clean & Randomized & Average\\
\midrule
\secrow{6}{Large-scale VLA policies ($>1.5$B)}
$\pi_0$~\cite{black2024pi0} & 3.20 & 7.32$\times$ & 65.92 & 58.40 & 62.16\\
$\pi_{0.5}$~\cite{pi05} & 3.40 & 7.78$\times$ & 82.74 & 76.76 & 79.75\\
ABot-M0~\cite{yang2026abot} & 5.90 & 13.50$\times$ & 86.06 & 85.08 & 85.57\\
GigaWorld-Policy~\cite{ye2026gigaworld} & 12.40 & 28.38$\times$ & 86.36 & 85.04 & 85.70\\
Qwen-VLA~\cite{wang2026qwenvla} & -- & -- & 86.10 & 87.20 & 86.65\\
LingBot-VLA~\cite{wu2026lingbot} & 4.20 & 9.61$\times$ & 88.56 & 86.68 & 87.62\\
Motus~\cite{bi2026motus} & 8.70 & 19.91$\times$ & 88.66 & 87.02 & 87.84\\
\secrow{6}{Lightweight VLA policies ($\leq 1.5$B)}
VLA-Adapter (Pro)~\cite{wang2025vlaadapter} & 1.50$^\dagger$ & 3.43$\times$ & 41.0 & 3.7$^*$ & 22.4\\
SmolVLA~\cite{shukor2025smolvla} & 0.45 & 1.03$\times$ & 59.4 & 61.3 & 60.4\\
X-VLA~\cite{zheng2025xvla} & 0.90 & 2.06$\times$ & 72.80 & 72.84 & 72.82\\
Evo-1~\cite{lin2026evo1} & 0.77 & 1.76$\times$ & 85.0 & 83.2 & 84.1\\
\turbo~\cite{xie2026turbovla} & 0.434 & 0.99$\times$ & 88.02 & 88.10 & 88.06\\
\method, dense queries & 0.437 & 1.00$\times$ & \textbf{90.00} & \second{90.00} & \second{90.00}\\
\oursrow
\textbf{\method + \gate} & 0.437 & 1.00$\times$ & \textbf{90.00} & \textbf{92.00} & \textbf{91.00}\\
\bottomrule
\end{tabular*}
\vspace{-3mm}
\end{table*}

\paragraph{Adapter optimization and separate gate fitting.}
All binding, anchor, and plan modules learn by backpropagation through Eq.~\eqref{eq:objective} while the backbone remains frozen, requiring no region or pose labels.
After microbatch accumulation, the adapter's global gradient norm is clipped to $1.0$ before AdamW updates with weight decay $10^{-4}$.
After fixing the action policy, we fit $g_\omega$ using weighted binary cross-entropy on the policy-matched query--reuse disagreement labels defined in \cref{sec:query}.
We calibrate the decision boundary $\vartheta$ on each candidate gate's own held-out query/anchor/bank trajectory; action prediction still uses the recorded expert-conditioned history.
Teacher queries used for labels cannot update anchors or cached chunks on skipped steps.
The bound $K{=}8$ independently enforces a maximum reuse gap; $\vartheta$ calibrates the operating point of the learned query probability.
Thus action-trained binding and refinement shape the plan, replay optimizes its executed commands, and the separately fitted gate selects when to refresh it.

\section{Experiments}
\label{sec:experiments}

We evaluate manipulation success, inference efficiency, and the mechanisms supporting instruction-responsive reuse across bimanual and single-arm benchmarks.

\subsection{Experimental Setup}
\label{sec:setup}

\paragraph{Benchmark and protocol.}
Following \turbo~\cite{xie2026turbovla}, we evaluate \robotwin tasks~\cite{chen2025robotwin} in Clean and Randomized settings using the official success criteria and horizons.
Success is averaged over tasks within each setting, then over the two settings.
Main comparisons and component ablations cover the same task--setting combinations.

\paragraph{Training.}
We freeze the 434.04M-parameter \turbo backbone, initialized from its 150k-step EMA checkpoint, and train a 2.96M-parameter adapter (0.437B total; 0.68\% overhead).
The 27,500 released demonstrations are divided into 24,750 training and 2,750 validation trajectories; the pretrained checkpoint has not seen these 2,750 validation demonstrations.
Inputs comprise three $224\!\times\!224$ RGB views and a 14-dimensional state, with 50-step action chunks.
Each update uses 50 task-balanced, 32-frame clips.
AdamW trains for 3,000 updates with 100 warm-up updates and cosine decay from $3\!\times\!10^{-5}$ to $3\!\times\!10^{-6}$.
Validation action and execution errors select the checkpoint.
The adapter uses the complete five-term joint-action objective in Eq.~\eqref{eq:objective}, without direct grounding or pose labels.
Gradients are accumulated across microbatches, globally clipped to norm 1.0, and updated with AdamW weight decay $10^{-4}$.
The supplementary material gives the loss reductions and history construction.

\paragraph{Inference measurement.}
Training and profiling use an RTX 4090.
Our event-triggered neural gate with maximum horizon $K{=}8$ (\gate) may refresh earlier when command disagreement arises, rather than following a fixed stride.
Control-step latency is profiled over 100 held-out clips covering all 50 tasks and both settings, with 32 steps each and three repetitions (9,600 timed steps), including preprocessing, scheduling, history maintenance, and temporal ensembling while excluding loading, simulation, communication, and video decoding.
Full-query comparisons use shared recorded inputs at batch size one, with all speedups computed against the baseline within the same run (details in the supplementary material).

\begin{figure*}[t]
\centering
\includegraphics[width=\linewidth]{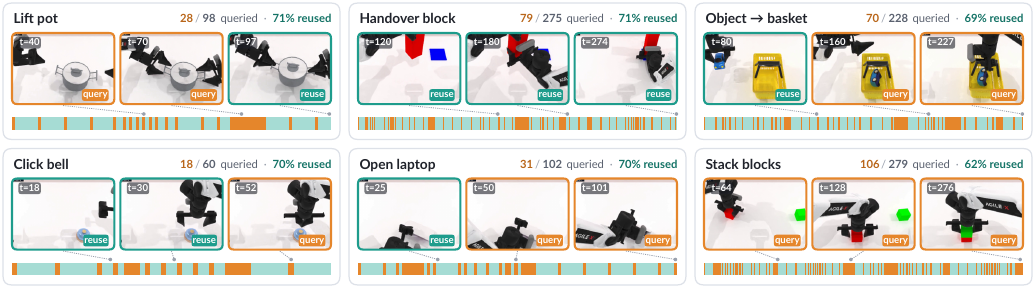}
\vspace{-5mm}
\caption{\textbf{Representative closed-loop neural-gated rollouts.}
Full queries (amber) alternate with reuse (teal) across lifting, handover, placement, pressing, hinge opening, and stacking, sustaining long reuse intervals during free motion while refreshing around contact transitions.}
\label{fig:qual}
\vspace{-2mm}
\end{figure*}

\subsection{Manipulation Performance and Efficiency}
\label{sec:main}

\paragraph{Overall performance.}
\Cref{tab:main} groups representative VLA policies into large-scale ($>1.5$B) and lightweight ($\leq 1.5$B) regimes.
At 0.437B parameters, \method reaches 90.00\% average success with dense queries and \textbf{91.00\%} with \gate, outperforming foundation models up to 12.4B ($28.38\times$ \method).
Within the lightweight regime, \method + \gate establishes a clear margin over prior compact VLAs---exceeding \turbo (88.06\%) by +2.94 points, Evo-1 (84.1\%) by +6.9 points, X-VLA (72.82\%) by +18.18 points, SmolVLA (60.4\%) by +30.6 points, and VLA-Adapter Pro (41.0\% Clean) by +49.0 Clean points, despite using fewer parameters than SmolVLA, Evo-1, X-VLA, and VLA-Adapter.
Notably, \method + \gate also surpasses dense querying by +2.00 points in the Randomized setting (92.00\% vs.\ 90.00\%): retaining grounded plans when commands agree acts as temporal commitment, suppressing high-frequency visual jitter from domain-randomized backgrounds during free-space motion.

\begin{table}[t]
\centering
\small
\setlength{\tabcolsep}{4pt}
\caption{\textbf{Measured inference efficiency.}
Each block is an independent shared-input run on one RTX 4090, batch size one.
Top: 96 timed full queries per model on two tasks, with speedup $T_{\rm row}/T_{\rm CUE}$.
Bottom: 9,600 control steps per method on fixed trajectories covering all 50 tasks, with speedup relative to dense \turbo in that run.
Implementation details are in the supplementary material.}
\label{tab:crossmodel}
\vspace{-2mm}
\begin{tabular*}{\linewidth}{@{\extracolsep{\fill}}lcc@{}}
\toprule
\headrow
Method & Latency & Speedup\\
\midrule
\secrow{3}{Full policy query (ms/query; CUE relative to row)}
\turbo & 34.46 & 1.27$\times$\\
X-VLA~\cite{zheng2025xvla} & 114.83 & 4.22$\times$\\
$\pi_{0.5}$~\cite{pi05} & 212.52 & 7.82$\times$\\
\oursrow
\textbf{\method} & \textbf{27.19} & 1.00$\times$\\
\midrule
\secrow{3}{Control step (ms/step; relative to dense TurboVLA)}
\turbo, dense queries & 35.74 & 1.00$\times$\\
\method, dense queries & 32.82 & 1.09$\times$\\
\oursrow
\textbf{\method + \gate} & \textbf{11.18} & \textbf{3.20$\times$}\\
\bottomrule
\end{tabular*}
\vspace{-3mm}
\end{table}

\paragraph{Neural-gated control.}
Across the 50-task profiling workload, \method + \gate reduces control-step latency from 35.74\,ms to \textbf{11.18\,ms} (\textbf{3.20$\times$} speedup over dense \turbo; \cref{tab:crossmodel}).
The gate issues 3,063 full queries over 9,600 steps---cutting full invocations by 68.09\% while refreshing proactively ahead of the $K{=}8$ cap when execution disagreement is predicted.
Applying the same schedule to unrefined \turbo yields 12.01\,ms/step (supplementary Tab.~S5) without improving over its dense accuracy, confirming that grounded, execution-aligned refinement is what makes skipped queries both faster and more reliable.

\paragraph{Full-query latency.}
On shared observations from \texttt{lift\_pot} and \texttt{handover\_block}, \method completes a full policy query in 27.19\,ms.
Because \method caches episode-invariant instruction encodings (\cref{sec:query}) and reuses projected backbone features, even a full query runs 1.27$\times$ faster than default \turbo (34.46\,ms), alongside 4.22$\times$ and 7.82$\times$ speedups over X-VLA and $\pi_{0.5}$.

\paragraph{Qualitative behavior.}
\Cref{fig:qual} visualizes closed-loop \robotwin rollouts under \gate.
The gate sustains extended reuse streaks during free-space approach and transport, while concentrating full refreshes around contact-rich transitions such as grasping, handover, and release.
Supplementary development studies further examine base preservation and executor design.

\subsection{Component Ablations}
\label{sec:ablations}

All six configurations are retrained with matched initialization, data, optimization budget, and checkpoint-selection rules, then evaluated across all 100 task--setting combinations with 100 rollouts each.
The controlled full-model retraining is the reference for the ablation suite.
Removing language-conditioned roles retains the backbone's language input; removing latent role anchors retains the ordered plan.
The dense-only variant replaces sparse execution and regret terms with dense counterparts at unchanged total weights.

\begin{table}[t]
\centering
\small
\setlength{\tabcolsep}{3.2pt}
\caption{\textbf{Controlled component ablations.}
Task-averaged success (\%) over 50 tasks in both settings, with 100 rollouts per task and setting.
Changes are relative to the full model in this retraining suite.
Reuse always uses the neural gate.}
\label{tab:ablations}
\vspace{-2mm}
\begin{tabular*}{\linewidth}{@{\extracolsep{\fill}}lcc@{}}
\toprule
\headrow
Configuration & Dense & Neural reuse\\
\midrule
\oursrow
\textbf{Full \method} & \textbf{89.58} & \textbf{90.63}\\
\quad w/o causal history & 87.50\dn{2.08} & 87.50\dn{3.13}\\
\quad w/o language-cond.\ roles & 86.46\dn{3.12} & 86.46\dn{4.17}\\
\quad w/o latent role anchors & 87.50\dn{2.08} & \textbf{90.63}\same\\
\quad w/o arm queries & \second{88.54}\dn{1.04} & \second{90.32}\dn{0.31}\\
\quad dense-only exec.\ supervision & 87.50\dn{2.08} & 89.58\dn{1.05}\\
\bottomrule
\end{tabular*}
\vspace{-3mm}
\end{table}

\Cref{tab:ablations} identifies language-conditioned roles and causal history as the largest contributors: removing them reduces neural-reuse success by 4.17 and 3.13 points, respectively.
Both components also improve dense-query performance, indicating benefits beyond query scheduling.
Training only dense execution reduces reuse success by 1.05 points, confirming the benefit of supervising commands composed from retained chunks.
Latent role anchors and arm-specific queries improve dense-query precision (+2.08 and +1.04 points), whereas under sparse reuse their spatial smoothing effect is largely absorbed by temporal ensembling over causal history.
Together, these results validate the complementary roles of explicit instruction grounding, local execution history, and sparse-execution supervision.

\subsection{Does Grounding Change Closed-Loop Target Selection?}
\label{sec:diagnostic}

We conduct a targeted \emph{instruction-only intervention} on LIBERO-Object~\cite{liu2023libero}.
For each of 30 fixed initial scenes, we retain the state and RGB observations and replace only the requested target; initial-state and RGB hashes match within every pair.
The policies are then executed under their respective instructions, so later observations may diverge because their actions differ.
This isolates instruction response at initialization without constraining the ensuing closed-loop behavior.

\begin{table}[t]
\centering
\small
\setlength{\tabcolsep}{3pt}
\caption{\textbf{Instruction-only target-switch diagnostic.}
Thirty matched initial scenes; only the target instruction changes.
Grasp denotes the first reliable grasp of the instructed target, and Completion requires its placement and stable release; original-instruction trials evaluate end-to-end completion.}
\label{tab:diagnostic}
\vspace{-2mm}
\begin{tabular*}{\linewidth}{@{\extracolsep{\fill}}llcc@{}}
\toprule
\headrow
Policy & Instruction & Grasp & Completion\\
\midrule
Official \turbo & Switched & 0/30 & 0/30\\
\method & Original & -- & 30/30\\
\oursrow
\textbf{\method} & Switched & \textbf{28/30} & \textbf{26/30}\\
\bottomrule
\end{tabular*}
\vspace{-3mm}
\end{table}

The original policy grasps the \emph{original} target first in 30/30 switched-instruction rollouts and places the newly requested target in the basket in 0/30.
\method retains 30/30 completions for the original instructions, switches its first reliable grasp correctly in 28/30 scenes, and completes the new placement with stable release in 26/30 (\cref{tab:diagnostic}).
For example, changing ``put the alphabet soup can in the basket'' to ``put the butter in the basket'' leaves the original policy reaching for the can, whereas \method grasps the butter and releases it in the basket.
These results demonstrate a substantial improvement in closed-loop language-conditioned target selection (scoring protocol in the supplementary material).

\subsection{LIBERO Comparison}
\label{sec:qual}

We additionally evaluate single-arm manipulation across the four standard LIBERO suites, complementing the bimanual \robotwin benchmark.
\Cref{tab:lightweight} compares \method with SmolVLA, DreamVLA, VLA-Adapter, and Evo-1~\cite{shukor2025smolvla,zhang2025dreamvla,wang2025vlaadapter,lin2026evo1}, with \turbo and \method evaluated in the same batch.

\begin{table}[t]
\centering
\small
\setlength{\tabcolsep}{2.4pt}
\caption{\textbf{LIBERO suite success (\%).}
\turbo and \method are evaluated in the same batch.
Average is the unweighted mean of the four suites.}
\label{tab:lightweight}
\vspace{-2mm}
\begin{tabular*}{\linewidth}{@{\extracolsep{\fill}}lccccc@{}}
\toprule
\headrow
Method & Spa. & Obj. & Goal & Long & Avg.\\
\midrule
SmolVLA~\cite{shukor2025smolvla} & 93.0 & 94.0 & 91.0 & 77.0 & 88.8\\
DreamVLA~\cite{zhang2025dreamvla} & 97.5 & 94.0 & 89.5 & 89.5 & 92.6\\
VLA-Adapter~\cite{wang2025vlaadapter} & 97.8 & 99.2 & 97.2 & 95.0 & 97.3\\
Evo-1~\cite{lin2026evo1} & 92.7 & 97.7 & 96.3 & 92.3 & 94.8\\
\midrule
\turbo & 97.40 & 99.60 & 94.80 & 93.60 & 96.35\\
\oursrow
\textbf{\method} & 98.40 & 99.60 & 96.60 & 95.00 & 97.40\\
\bottomrule
\end{tabular*}
\vspace{-3mm}
\end{table}

\method averages \textbf{97.40\%}, \textbf{1.05} points above \turbo at 96.35\%.
Spatial, Goal, and Long improve by 1.00, 1.80, and 1.40 points, respectively, while Object matches \turbo at 99.60\%.
This average exceeds SmolVLA, DreamVLA, Evo-1, and VLA-Adapter (97.3\%); whereas these lightweight policies approach saturation on single-arm LIBERO suites, \method uniquely sustains high reliability on 50-task bimanual \robotwin manipulation (\cref{tab:main}).

\section{Limitations}
\label{sec:limitations}

Our current target--reference representation and short history window emphasize local relational manipulation.
Extending them to instructions with multiple changing referents and long-range dependencies remains an important direction.
The target-switch diagnostic establishes improved instruction-conditioned behavior, but does not exhaust linguistic variation such as paraphrases, compositional relations, and ambiguous references.
Because geometry-structured features are learned through action losses, behavioral gains alone do not establish their metric accuracy or interpretability as physical poses.
Finally, the neural gate predicts policy-relative command disagreement rather than the eventual consequences of an action.
Task-aware uncertainty and error-cost sensitivity may improve this trade-off when interaction outcomes emerge beyond the gate's short lookahead.

\section{Conclusion}
\label{sec:conclusion}

We introduced \method, which makes action reuse part of policy adaptation rather than treating it only as an inference optimization.
Action-trained semantic binding, local history, and geometry-structured latent plans guide bounded corrections to a frozen backbone; dense/sparse replay trains the commands formed by temporal ensembling, and a neural gate selects full-policy refreshes.
With 2.96M additional parameters, \method reaches 91.00\% success across all 50 \robotwin tasks and cuts control-step latency to 11.18\,ms (3.20$\times$ faster than dense \turbo), while raising counterfactual target-switch completion from 0/30 to 26/30.
Together, these results establish grounded, execution-aligned adaptation as an effective route to fast and instruction-responsive compact VLA control.

\section*{LLM Usage Statement}
OpenAI ChatGPT assisted with code refinement, language editing, and organization of the manuscript, reference checking, LaTeX formatting, and preparation of tables and figure assets from experimental results.
The reported experiments were conducted by the authors; ChatGPT was not used to run the robot experiments.
The authors are responsible for the scientific claims and the final manuscript.

{
    \small
    \bibliographystyle{ieeenat_fullname}
    \bibliography{main}
}
\clearpage
\appendix
\setcounter{figure}{0}
\setcounter{table}{0}
\setcounter{equation}{0}
\renewcommand{\thefigure}{S\arabic{figure}}
\renewcommand{\thetable}{S\arabic{table}}
\renewcommand{\theequation}{S\arabic{equation}}
\renewcommand{\theHfigure}{supp.\arabic{figure}}
\renewcommand{\theHtable}{supp.\arabic{table}}
\renewcommand{\theHequation}{supp.\arabic{equation}}
\section*{Supplementary Material}
This supplementary material details the training and checkpoint-selection configuration (\cref{app:implementation}), the complete five-term action objective, gradient flow, and causal GRU history construction (\cref{app:objective}), the evaluation protocol and counterfactual instruction-switch scoring rules (\cref{app:evaluation}), execution-aware neural query-gate supervision and runtime mechanics (\cref{app:neuralgate}), cross-model and cross-suite latency benchmarks (\cref{app:speed}), historical development diagnostics (\cref{app:development}), and real-world block-to-basket manipulation on PiperX (\cref{app:realworld}).

\section{Training and Evaluation Details}
\label{app:implementation}

\paragraph{Data split and checkpoint selection.}
We freeze the 434,036,269-parameter \turbo~\cite{xie2026turbovla} backbone, initialized from its 150k-step EMA checkpoint, and train a 2,961,594-parameter grounded refinement adapter (436,997,863 total parameters, or 0.437B; 0.68\% parameter overhead).
On \robotwin~\cite{chen2025robotwin}, the policy receives three $224\!\times\!224$ RGB camera views, a 14-dimensional bimanual proprioceptive state, and a natural-language instruction, predicting $H{=}50$ future steps.
The 27,500 released demonstrations (2,500 Clean and 25,000 Randomized across the 50 tasks) follow the exact same 9:1 episode-grouped train/validation partition used when training the 150k-step EMA \turbo checkpoint: paired Clean and Randomized episode identifiers are kept on the same side of the split, yielding 24,750 training trajectories (2,250 Clean and 22,500 Randomized) and 2,750 held-out validation trajectories (250 Clean and 2,500 Randomized).
Consequently, neither the pretrained 150k-step EMA backbone nor the refinement adapter has seen any of the 2,750 validation demonstrations, ensuring zero cross-split leakage in \cref{tab:validation}.
Each trajectory supplies one fixed 32-frame visual clip while retaining the full state--action sequence for causal history windows and future chunk targets.
Every optimization step samples one clip per task, drawing Clean and Randomized variants in a 1:10 ratio.

Model selection uses 400 fixed held-out validation clips, evaluating candidate raw and EMA checkpoints every 250 updates.
Feasible candidates must satisfy a mean first-step action error of at most the frozen-base error plus $0.0005$ and a worst-task degradation of at most $0.0015$; feasible checkpoints are then ranked lexicographically by mean first-step error, sparse executed-command error, and base-relative regret.
This procedure selects the raw checkpoint at update 2,500 for the main evaluation.
\Cref{tab:implementation} summarizes the complete model, optimization, and reuse-curriculum hyperparameters.

\begin{table}[t]
\centering
\small
\setlength{\tabcolsep}{4pt}
\renewcommand{\arraystretch}{1.08}
\caption{\textbf{Training configuration on \robotwin.}
Action bounds and noise scales are expressed in normalized joint coordinates.}
\label{tab:implementation}
\vspace{-2mm}
\begin{tabularx}{\linewidth}{@{}l>{\raggedright\arraybackslash}X@{}}
\toprule
\headrow
Setting & Value\\
\midrule
\secrow{2}{Model}
Backbone / adapter params & 434,036,269 (150k EMA) / \textbf{2,961,594}\\
Visual input & three $224\!\times\!224$ RGB views\\
Action horizon / clip & $H{=}50$ / 32 control steps\\
History / GRU width & 8 control steps / 128\\
History entry (bimanual) & 14 state + 14 previous action + 1 time\\
GRU hidden state & reset on each window invocation\\
Role / decoder width & $D{=}256$ / 256\\
Plan decoder & 2 layers, 4 heads, FFN 1,024\\
Residual bound & $m{=}0.02$; grippers keep base actions\\
Residual init.\ / arithmetic & zero output layer / FP32\\
\midrule
\secrow{2}{Optimization}
Hardware & one NVIDIA GeForce RTX 4090\\
Batch & 50 task-balanced clips $\times$ 32 positions\\
Optimizer & AdamW, $\beta{=}(0.9,0.95)$, wd $10^{-4}$\\
Updates / warm-up & 3,000 / 100\\
Learning rate & $3{\times}10^{-5}\!\rightarrow\!3{\times}10^{-6}$, cosine\\
Global grad.\ norm / EMA & 1.0 after accumulation / 0.995\\
\midrule
\secrow{2}{Reuse exposure}
Gap values & $\{1,2,4,8\}$\\
Gap probabilities & $\{0.10,0.15,0.25,0.50\}$\\
Gap curriculum & max.\ 1/2/4/8 from update 0/100/200/300\\
History augmentation & 50\% truncation; Gaussian $\sigma{=}0.002$\\
\bottomrule
\end{tabularx}
\vspace{-3mm}
\end{table}

\paragraph{Execution supervision and augmentation.}
Dense and sparse executed-command losses (\main{sec:execution}) are evaluated on the 12 joint-action dimensions after timestamped temporal ensembling; the two gripper channels remain fixed to the frozen base predictions and are excluded from all adapter losses.
During training replay, each sparse query mask starts with an initial query, forces refreshes on the four steps immediately following a demonstration gripper-state transition, and samples additional refreshes independently with probability $0.08$ at remaining steps, subject to the active gap curriculum in \cref{tab:implementation}.
History truncation and additive Gaussian noise ($\sigma{=}0.002$) perturb only past history entries, leaving the current observation $I_t$, current state $s_t$, and target actions unperturbed.

\begin{table}[t]
\centering
\small
\setlength{\tabcolsep}{4pt}
\caption{\textbf{Held-out command fitting.}
Normalized 12-joint MAE ($\times 10^{-3}$) across the 400 validation clips for the selected checkpoint (update 2,500).
Relative reductions are computed from the displayed rounded values.}
\label{tab:validation}
\vspace{-2mm}
\begin{tabular*}{\linewidth}{@{\extracolsep{\fill}}lccc@{}}
\toprule
\headrow
Target & Frozen base & \method & Reduction\\
\midrule
First-step action & 1.755 & \cellcolor{cvioletl}\textbf{1.634} & {\color{cviolet}\textbf{6.89\%}}\\
Dense exec.\ command & 1.513 & \cellcolor{cvioletl}\textbf{1.393} & {\color{cviolet}\textbf{7.93\%}}\\
Sparse exec.\ command & 1.770 & \cellcolor{cvioletl}\textbf{1.652} & {\color{cviolet}\textbf{6.67\%}}\\
\bottomrule
\end{tabular*}
\vspace{-3mm}
\end{table}

\paragraph{Held-out command fitting.}
\Cref{tab:validation} compares the selected \method checkpoint against the frozen \turbo backbone on the 400 held-out clips.
\method consistently reduces first-step prediction error as well as executed-command error under both dense and sparse temporal ensembling, directly reflecting the execution-aligned objective in \main{sec:execution}.

\paragraph{Online query scheduling at evaluation.}
Closed-loop reuse experiments deploy the learned execution-aware \gate scheduler with maximum reuse horizon $K{=}8$.
Because the neural gate proactively triggers refreshes whenever command disagreement is predicted, executed rollouts follow an adaptive, state-dependent schedule rather than a fixed eight-step stride.
On a queried step, the policy appends one refined chunk to the timestamped bank and updates the visual anchor $\tau_t$; on a reused step, it bypasses image encoding, multimodal fusion, ACT decoding, and residual refinement while advancing the existing bank by elapsed control steps without duplicating entries.
Episode-invariant BERT instruction encodings are computed once and cached; starting a new episode or changing the instruction clears the retained chunk bank, refreshes the cached text features, and forces an immediate query (\main{sec:query}).
Throughout deployment, the rolling history buffer records observed states and actually issued commands at every control step (\cref{app:history}).
Supervision, calibration, and exact boundary resets of \gate are detailed in \cref{app:neuralgate}.

\section{Complete Action Objective and History Construction}
\label{app:objective}

\subsection{Loss Terms, Weights, and Reductions}

As formulated in \maineq{eq:objective}, the refinement adapter is trained exclusively with five joint-action loss terms:
\begin{equation}
\begin{aligned}
\cL={}&\cL_{\rm BC}+0.5\cL_{\rm exec}+0.5\cL_{\rm regret}\\
&+0.1\cL_{\rm shrink}+0.25\cL_{\rm xreg}.
\end{aligned}
\label{eq:supp_objective}
\end{equation}
All five terms operate in normalized coordinates over the 12 bimanual joint channels $\cA_c$ (or the non-gripper arm channels in the single-arm $M{=}1$ instantiation).
The gripper channels are inherited directly from $A_t^0$ and receive zero loss gradient, whereas the GRU history encoder still observes the full 14-dimensional bimanual state and 14-dimensional previous command (\cref{app:history}).

\paragraph{Channel-averaged errors prior to hinge operations.}
At each valid future offset $h$ of a chunk, we define the 12-joint mean absolute errors:
\begin{equation}
\begin{aligned}
\operatorname{MAE}_{12}(x,y)&=\frac1{12}\sum_{j\in\cA_c}|x_j-y_j|,\\
e&=\operatorname{MAE}_{12}(\widehat a,a^*),\qquad
e^0=\operatorname{MAE}_{12}(a^0,a^*),\\
D&=\operatorname{MAE}_{12}(\widehat a,a^0).
\end{aligned}
\end{equation}
At each valid control step $t$, let $c^d$, $c^s$, and $c^{0d}$ denote the corrected dense, corrected sparse, and frozen-base dense commands obtained after temporal ensembling in native action units and subsequent renormalization (\maineq{eq:execution}):
\begin{equation}
\begin{aligned}
E_d&=\operatorname{MAE}_{12}(c^d,a_t^*),\\
E_s&=\operatorname{MAE}_{12}(c^s,a_t^*),\\
E_{0d}&=\operatorname{MAE}_{12}(c^{0d},a_t^*).
\end{aligned}
\end{equation}
Both dense and sparse execution-regret hinges use the frozen base's \emph{dense} ensemble command $c^{0d}$ as their shared baseline, penalizing sparse reuse whenever it degrades command accuracy below dense base control.

\begin{table*}[t]
\centering
\small
\setlength{\tabcolsep}{5pt}
\renewcommand{\arraystretch}{1.18}
\caption{\textbf{Complete adapter training objective.}
Each $\operatorname{MAE}_{12}$ averages across the 12 joint channels prior to any positive-part $[\cdot]_+$ operation.
$\langle\cdot\rangle_{\rm chunk}$ and $\langle\cdot\rangle_{\rm exec}$ denote the masked, clip-balanced reductions in \cref{eq:masked_reduction}.
All binding and latent-plan parameters learn solely through these five action terms.}
\label{tab:losses}
\begin{tabularx}{\textwidth}{@{}l l c X@{}}
\toprule
\headrow
Term & Definition & Weight & Role\\
\midrule
$\cL_{\rm BC}$ & $\langle e\rangle_{\rm chunk}$ & $1$ & Fit each future joint-action offset in the refined chunk to the expert.\\
$\cL_{\rm exec}$ & $\langle(E_d+E_s)/2\rangle_{\rm exec}$ & $0.5$ & Fit temporally ensembled commands under both dense and sparse query masks.\\
$\cL_{\rm regret}$ & $\langle[e-e^0]_+\rangle_{\rm chunk}$ & $0.5$ & Penalize chunk-level joint error exceeding that of the frozen base.\\
$\cL_{\rm shrink}$ & $\langle D\rangle_{\rm chunk}$ & $0.1$ & Regularize the magnitude of realized joint corrections relative to $A^0$.\\
$\cL_{\rm xreg}$ & $\langle[E_d-E_{0d}]_+ + [E_s-E_{0d}]_+\rangle_{\rm exec}$ & $0.25$ & Penalize dense or sparse executed-command error exceeding dense base execution.\\
\bottomrule
\end{tabularx}
\end{table*}

\paragraph{Masked, clip-balanced reductions.}
Let $\mathcal T_n$ index the valid control steps of clip $n\in\{1,\dots,N\}$, and let $\mathcal H_{n,t}$ index the valid (unpadded) future offsets of the chunk predicted at step $t$.
For per-offset scalars $F_{n,t,h}$ and per-step command scalars $G_{n,t}$, the reductions in \cref{tab:losses} are
\begin{equation}
\begin{aligned}
\langle F\rangle_{\rm chunk}
 &=\frac1N\sum_{n=1}^{N}\frac1{|\mathcal T_n|}\sum_{t\in\mathcal T_n}
   \frac1{|\mathcal H_{n,t}|}\sum_{h\in\mathcal H_{n,t}}F_{n,t,h},\\
\langle G\rangle_{\rm exec}
 &=\frac1N\sum_{n=1}^{N}\frac1{|\mathcal T_n|}\sum_{t\in\mathcal T_n}G_{n,t}.
\end{aligned}
\label{eq:masked_reduction}
\end{equation}
Averaging over $\mathcal H_{n,t}$ before $\mathcal T_n$ and $N$ ensures that boundary steps near episode termination and clips of varying valid lengths receive balanced weight without padding bias.
Crucially, $[z]_+=\max(z,0)$ in $\cL_{\rm regret}$ and $\cL_{\rm xreg}$ is applied to the scalar difference of 12-joint MAEs rather than coordinate-wise, permitting beneficial cross-joint trade-offs within a step while penalizing net degradation.

\paragraph{Effective branch weights and dense-only ablation.}
Expanding $\cL_{\rm exec}$ gives
\begin{equation}
0.5\cL_{\rm exec}=0.25\langle E_d\rangle_{\rm exec}+0.25\langle E_s\rangle_{\rm exec},
\end{equation}
while $\cL_{\rm xreg}$ sums its two hinges without a factor of $1/2$, assigning an identical effective weight of $0.25$ to each execution-imitation term and each execution-regret hinge.
In the \emph{dense-only exec.\ supervision} ablation of \maintab{tab:ablations} (\main{sec:ablations}), the sparse replay terms are replaced by dense counterparts at preserved total weights: $\cL_{\rm exec}^{\rm dense}=\langle E_d\rangle_{\rm exec}$ (weighted by $0.5$) and $\cL_{\rm xreg}^{\rm dense}=2\langle[E_d-E_{0d}]_+\rangle_{\rm exec}$ (weighted by $0.25$), isolating the effect of sparse-ensemble exposure from overall loss scale.

\subsection{Gradient Flow and Latent Plan Structure}

The composite objective in \cref{eq:supp_objective} is backpropagated end-to-end through all trainable adapter parameters while the \turbo backbone remains completely frozen.
After accumulating gradients across microbatches, we clip the global $\ell_2$ norm of the adapter gradients to $1.0$ and update parameters via AdamW (weight decay $10^{-4}$), without auxiliary gradient projection or multi-task gradient surgery.

In \maineq{eq:geometry}, each future offset $h$ and arm stream $b\in\{1,\dots,M\}$ ($M{=}2$ for bimanual \robotwin; $M{=}1$ for single-arm LIBERO) forms a 10-dimensional pose-structured latent tuple $[\widehat p_{t,h,b}\in\mathbb{R}^3;\,\widehat r^{(6)}_{t,h,b}\in\mathbb{R}^6;\,\widehat g_{t,h,b}\in\mathbb{R}]$, combining role-anchored translation-like coordinates $\widehat p_{t,h,b}$ (with a learned scalar gate modulating the reference anchor $\widetilde c_{t,{\rm ref}}$), a Gram--Schmidt orthonormalized 6D orientation-like representation $\widehat r^{(6)}_{t,h,b}$, and a scalar interaction feature $\widehat g_{t,h,b}$, before projection by $f_{\rm pose}$ and addition of time and arm slot embeddings $e_h^{\rm slot}+e_b^{\rm slot}$.
All role-binding weights, role anchors $\widetilde c_{t,r}$, reference gates, and pose-structured features receive gradients solely from the five joint-action losses in \cref{tab:losses}, without ground-truth instance masks, object centers, or 3D end-effector pose labels.
Accordingly, this SE(3)-inspired factorization acts as a structural inductive bias for action refinement rather than a metrically calibrated pose estimator.
Once the adapter weights are fixed, the neural query gate $g_\omega$ is trained in a separate stage (\cref{app:neuralgate}) so its binary cross-entropy loss never perturbs the action policy.

\subsection{Causal GRU History and Replay Semantics}
\label{app:history}

The history encoder processes a local sliding window of the latest eight control steps (\maineq{eq:history}).
In bimanual experiments, each window entry has 29 dimensions: the 14-dimensional robot joint/gripper state $s_i$, the 14-dimensional previous command, and a scalar relative-time offset $\Delta_{i,t}$.
On every policy query, the GRU starts from a zero hidden state and encodes this eight-step window afresh; no recurrent state persists across successive policy calls, keeping the representation strictly local and bounded in horizon.

\begin{table*}[t]
\centering
\small
\setlength{\tabcolsep}{5pt}
\renewcommand{\arraystretch}{1.12}
\caption{\textbf{History conditioning and command-replay semantics.}
Dense and sparse replay supervise different temporal-ensemble mixtures over shared predicted chunks without unrolling separate recurrent histories.}
\label{tab:history_semantics}
\begin{tabularx}{\textwidth}{@{}p{0.17\textwidth}p{0.35\textwidth}X@{}}
\toprule
\headrow
Stage & Command input to the history encoder & Dense/sparse relationship\\
\midrule
Adapter training & Previous expert action $a^*_{i-1}$ from the recorded demonstration. & Dense and sparse branches share the exact same expert-conditioned history window $\mathcal H_t^*$ and GRU embedding $h_t$.\\
Command replay & Predicted chunks $\widehat A_\tau$ are combined by the timestamped executor under dense or sparse query masks. & Identical predicted chunks are reused across both masks; ensembled commands $c^d,c^s$ are supervised offline and never fed back into the GRU.\\
Closed-loop deployment & Previous command $u_{i-1}$ actually issued by the temporal executor. & Each closed-loop rollout maintains its own causal window of observed states and issued commands at every control step.\\
\bottomrule
\end{tabularx}
\end{table*}

\paragraph{Why shared history with dual replay masks works.}
As summarized in \cref{tab:history_semantics}, for each training clip the adapter predicts refined chunks $\widehat A_t$ once from the recorded observations and expert-conditioned history $\mathcal H_t^*$.
Dense replay admits every predicted chunk into the timestamped bank, whereas sparse replay admits only chunks selected by the curriculum mask, thereby exposing later chunk offsets and heterogeneous chunk-age mixtures to the 12-joint command losses $E_d,E_s$ and regret hinges (\cref{tab:losses}).
Conditioning offline predictions on $\mathcal H_t^*$ avoids off-policy state-simulation drift and recurrent backpropagation instability while directly training chunks to compose cleanly under skipped queries; at runtime, $a^*_{i-1}$ is seamlessly replaced by the executed ensemble command $u_{i-1}$.

\section{Evaluation Protocol and Instruction-Switch Diagnostic}
\label{app:evaluation}

\subsection{Task-Averaged Success and Baseline Conventions}
\label{app:protocol}

Our primary \robotwin evaluation and all six controlled component ablations (Tabs.~\ref*{tab:main} and~\ref*{tab:ablations} of the main paper) cover all 50 tasks under both Clean and Randomized settings.
Following the standard \turbo evaluation protocol~\cite{xie2026turbovla}, each task--setting pair is evaluated over 100 closed-loop rollouts, totaling 10,000 rollouts per locally evaluated configuration.
For domain setting $d\in\{\mathrm{Clean},\mathrm{Randomized}\}$, the setting score is the unweighted mean across tasks,
\begin{equation}
\operatorname{SR}_d=\frac{100}{50}\sum_{j=1}^{50}\left(\frac{1}{100}\sum_{n=1}^{100}y_{j,d,n}\right),
\quad y_{j,d,n}\in\{0,1\},
\end{equation}
and overall success is $(\operatorname{SR}_{\rm Clean}+\operatorname{SR}_{\rm Randomized})/2$.

In \maintab{tab:main}, prior foundation and lightweight VLA scores follow their published \robotwin benchmark evaluations~\cite{xie2026turbovla}; specifically, for VLA-Adapter (Pro)~\cite{wang2025vlaadapter}, $^\dagger$ denotes the 1.5B Pro configuration scale and $^*$ indicates its reported score under the domain-randomized benchmark setting.
When applying our learned \gate schedule directly to the unrefined \turbo checkpoint across all 50 tasks (\main{sec:main}), closed-loop evaluation yields 90.00\% Clean and 86.00\% Randomized success (88.00\% average).
Thus, skipping queries on the unrefined base fails to improve over its 88.06\% dense benchmark score (88.02\% Clean, 88.10\% Randomized) and degrades Randomized performance by 2.10 points, whereas \method + \gate raises Randomized success to 92.00\% and overall success to 91.00\%.
For the component ablations in \maintab{tab:ablations}, all six variants are trained from identical initialization under a matched optimization budget and checkpoint-selection rule; the matched-budget full retraining (89.58\% dense, 90.63\% neural reuse) serves as the within-suite reference, distinct from the selected main checkpoint in \maintab{tab:main}.

On single-arm LIBERO (\maintab{tab:lightweight}), we evaluate all four standard suites (LIBERO-Spatial, -Object, -Goal, and -Long).
\turbo and \method are evaluated in the same controlled batch, achieving unweighted four-suite averages of $(97.40+99.60+94.80+93.60)/4=96.35\%$ and $(98.40+99.60+96.60+95.00)/4=97.40\%$, respectively.
Suite-level LIBERO evaluations, the counterfactual instruction-switch intervention below, and the latency benchmarks in \cref{app:speed} are conducted as separate protocols and are never pooled across batches.

\subsection{Counterfactual Target-Switch Diagnostic and Scoring Protocol}
\label{app:diagnostic}

To test whether explicit role binding remedies visually dominated grasping (\main{sec:diagnostic}; \maintab{tab:diagnostic}), we construct 30 paired initial scenes on LIBERO-Object~\cite{liu2023libero}.

\paragraph{Scene pairing and closed-loop intervention.}
Within each of the 30 pairs, the simulator state and initial multi-view RGB frame hashes are verified to be bit-identical between the \emph{Original} and \emph{Switched} conditions.
At $t{=}0$, only the target noun phrase in the language instruction is replaced with another graspable object visible in that scene (e.g., changing \emph{``put the alphabet soup can in the basket''} to \emph{``put the butter in the basket''} under the exact same tabletop layout).
Once closed-loop rollout begins, each policy acts freely on its own generated commands and receives the resulting simulator observations; future frames naturally diverge as trajectories separate.

\paragraph{Scoring protocol.}
Each substituted-instruction rollout is evaluated at two nested behavioral checkpoints:
\begin{itemize}[leftmargin=*,itemsep=1pt,topsep=2pt]
\item \textbf{First reliable grasp (\emph{Grasp}):} Scored $1$ if and only if the robot's first sustained grasp-and-lift contact acquires the newly requested target object without first grasping or lifting the original distractor object.
\item \textbf{End-to-end placement (\emph{Completion}):} Scored $1$ if and only if the robot transports the newly requested target into the basket, executes a stable gripper release, and satisfies the official terminal LIBERO-Object task predicate. Reaching toward the object, transient contact, slipped grasps, or holding the target above/inside the basket without stable release is scored $0$.
\end{itemize}
Original-instruction control trials verify preservation of baseline task competence and are scored directly by terminal \emph{Completion} without a separate first-grasp tally.

\paragraph{Results and distinction from intermediate localization.}
Under switched instructions, official \turbo directs its first grasp toward the \emph{original} target in all 30/30 scenes ($0/30$ \emph{Grasp}, $0/30$ \emph{Completion}).
\method preserves $30/30$ completions under the original instructions, redirects its first reliable grasp to the newly requested target in $28/30$ switched scenes ($93.33\%$), and achieves full placement with stable release in $26/30$ ($86.67\%$).
In a separate diagnostic of an earlier geometry-supervised prototype (\main{sec:related}), the intermediate role-attention head localized the switched target in $30/30$ matched initial images.
Reporting that localization check separately from our action-trained policy's $28/30$ grasp and $26/30$ completion rates underscores that recognizing a changed referent at $t{=}0$ is necessary but not sufficient for completing closed-loop manipulation.

\section{Execution-Aware Neural Query Gate: Supervision and Calibration}
\label{app:neuralgate}

The \gate scheduler deploys the lightweight learned gate $g_\omega$ introduced in \main{sec:query}.
Here we detail its input representation, counterfactual command-disagreement supervision, causal threshold calibration, and step-by-step online execution loop.

\paragraph{Gate features and forced-refresh boundary rules.}
For each camera view, downsampling operator $\cT$ maps the current RGB frame $I_t$ and the frame $I_{\tau_t}$ from the most recent actual policy query $\tau_t$ to $16\!\times\!16$ thumbnails.
Alongside these visual thumbnails, context vector $\xi_t$ summarizes proprioceptive state and issued-command deltas since $\tau_t$, the candidate command currently available from the retained bank $\cB_t^-$, the elapsed plan age $t-\tau_t$, and bank coverage/consistency statistics:
\begin{equation}
\begin{aligned}
x_t &= [\operatorname{vec}(\cT(I_t));\,\operatorname{vec}(\cT(I_{\tau_t}));\,\xi_t],\\
p_t &= \sigma(g_\omega(x_t)),\qquad q_t^{\rm net}=\mathbf 1[p_t\geq\vartheta].
\end{aligned}
\label{eq:neural_query}
\end{equation}
Whenever reuse is admissible, the binary refresh decision in \maineq{eq:query} equals $q_t=q_t^{\rm net}$.
Consistent with \main{sec:query}, reuse is strictly scoped to a single episode and an unchanged instruction: at episode start ($t{=}0$) or upon any instruction change ($\ell_t\neq\ell_{t-1}$), the controller clears the retained bank ($\cB_t^-\leftarrow\emptyset$), recomputes and caches the BERT instruction features $L\leftarrow E_\ell(\ell_t)$, and forces $q_t{=}1$.
Within an unchanged instruction, a full policy query ($q_t{=}1$) is also deterministically enforced if $\cB_t^-$ lacks unexpired chunk support for step $t$ or when the elapsed reuse gap reaches $t-\tau_t\geq K$ ($K{=}8$ in all reported \gate experiments).
Thus $K{=}8$ acts strictly as an upper bound on open-loop reuse, whereas $\vartheta$ calibrates the operating point of the learned probability $p_t$ rather than thresholding raw pixel, state, or force differences.

\paragraph{Policy-matched counterfactual supervision.}
After freezing both the \turbo backbone and the trained refinement adapter, we generate binary supervision labels from the deployed policy's own temporal-ensemble behavior.
At step $t$ with pre-decision bank $\cB_t^-$, we form two counterfactual branches: the \emph{reuse} branch retains $\cB_t^-$ unchanged, while the \emph{query} branch appends the fresh corrected chunk $\widehat A_t$ predicted at step $t$.
Both banks are rolled forward through the shared timestamped executor (\maineq{eq:execution}) over the short lookahead supported by $\cB_t^-$ without further queries.
The ground-truth label is $y_t^{\rm gate}=1$ if the continuous 12-joint executed commands of the two branches deviate beyond the configured action tolerance or if any resulting binary gripper command differs, and $0$ otherwise.
This directly supervises whether recomputation alters the \emph{executed robot command}, filtering out benign background or self-motion pixel changes while requiring zero full-policy evaluation on skipped steps at runtime.

\paragraph{Causal calibration and online execution loop.}
We fit $g_\omega$ via class-weighted binary cross-entropy and calibrate $\vartheta$ on held-out validation clips by unrolling each candidate threshold along its own causal trajectory of query times, visual anchors $\tau_t$, and chunk banks $\cB_t^\pm$.
Teacher chunks computed offline to construct labels never enter the student's bank or advance $\tau_t$ when $q_t{=}0$, preventing oracle leakage during calibration (while offline chunk predictions retain the recorded history windows of \cref{app:history}).
At closed-loop deployment, each control step $t$ proceeds as follows:
\begin{enumerate}[leftmargin=*,itemsep=1pt,topsep=2pt]
\item \textbf{Reset on episode/instruction change and check boundaries:} If $t{=}0$ or the instruction changed ($\ell_t\neq\ell_{t-1}$), clear the retained chunk bank ($\cB_t^-\leftarrow\emptyset$) so no prior-instruction chunks remain, encode and cache $L\leftarrow E_\ell(\ell_t)$ (resetting the rolling history window if $t{=}0$), and set $q_t\leftarrow 1$. Otherwise, if $\cB_t^-$ has no unexpired entry covering $t$ or $t-\tau_t\geq K$, set $q_t\leftarrow 1$; else evaluate $x_t$ and set $q_t\leftarrow \mathbf 1[\sigma(g_\omega(x_t))\geq\vartheta]$.
\item \textbf{Refresh or bypass:} If $q_t{=}1$, encode the eight-step state--command window via the GRU, run the frozen visual encoder, fusion module, ACT decoder (using the cached $L$ for $\ell_t$), and refinement head to obtain $\widehat A_t$, commit $\cB_t^+\leftarrow \cB_t^-\cup\{(t,\widehat A_t)\}$ (containing only active-instruction chunks), and update $\tau_t\leftarrow t$. If $q_t{=}0$, bypass all backbone and adapter modules and set $\cB_t^+\leftarrow \cB_t^-$.
\item \textbf{Execute and log:} Issue ensemble command $u_t=\cE(\cB_t^+,t)$ (\maineq{eq:execution}) and append $[s_t;\,u_{t-1};\,\Delta]$ to the rolling history buffer for step $t{+}1$.
\end{enumerate}
This neural-gated schedule underpins the 11.18\,ms/step ($3.20\times$) benchmark result in \cref{tab:timing}, which is distinct from the open-loop fixed-stride K8 baseline timed in \cref{app:timing}.
Because $g_\omega$ estimates short-horizon policy-relative command disagreement, it serves as an execution-aligned computation scheduler rather than a formal closed-loop safety certificate.

\section{Detailed Inference-Speed Comparisons}
\label{app:speed}

Our timing evaluations separate per-query latency (a complete image-conditioned policy call) from amortized closed-loop control-step latency under selective reuse.
In \maintab{tab:crossmodel}, \method + \gate achieves 11.18\,ms per control step ($3.20\times$ faster than dense \turbo) on the 50-task workload detailed in \cref{tab:timing}.
Open-loop fixed-interval K8 (refreshing strictly every eight steps) is a distinct schedule profiled in a separate ablation session (\cref{tab:timing_ablation}); its $8.25\times$ within-session ratio is not interchangeable with adaptive \gate control.
Likewise, two-task cross-model full-query benchmarks (\cref{app:crossmodel}) and single-arm LIBERO timings (\cref{app:libero_speed}) are measured in self-contained runs, with speedups computed strictly against the reference baseline within the same session.

\subsection{50-Task EventK8 Control-Step Profiling}
\label{app:timing}

The 50-task control-step benchmark comprises 100 held-out clips spanning all 50 \robotwin tasks across Clean and Randomized settings, with 32 control steps per clip and three timed repetitions following warm-up (9,600 timed steps per configuration).
Within each repetition, total wall-clock inference time is divided by 9,600, and we report the median ms/step across repetitions.
Measured time includes image preprocessing, neural query gating, rolling history maintenance, backbone/adapter forward passes on queried steps, and timestamped temporal ensembling; checkpoint loading, offline video decoding, simulator stepping, and IPC are excluded.
The main paper rounds 35.7375, 32.8178, and 11.1828\,ms/step (\cref{tab:timing}) to 35.74, 32.82, and 11.18\,ms/step (\maintab{tab:crossmodel}).

\begin{table}[t]
\centering
\small
\setlength{\tabcolsep}{3.2pt}
\caption{\textbf{\gate control-step profiling on the 50-task fixed-trajectory workload.}
All rows share the exact same 9,600-step input stream on one RTX 4090.
Speedups divide dense \turbo latency (35.7375\,ms/step) by each unrounded latency before rounding to two decimals (unrounded ratios: 2.9748, 1.0890, and 3.1958).
\turbo + \gate and \method + \gate execute the same 3,063-query schedule.}
\label{tab:timing}
\begin{tabular*}{\linewidth}{@{\extracolsep{\fill}}lrrr@{}}
\toprule
\headrow
Configuration & ms/step & Queries & Speedup\\
\midrule
\turbo, dense & 35.7375 & 9,600 & 1.00$\times$\\
\turbo + \gate & 12.0134 & 3,063 & 2.97$\times$\\
\method, dense & 32.8178 & 9,600 & 1.09$\times$\\
\oursrow
\method + \gate & \textbf{11.1828} & \textbf{3,063} & \textbf{3.20$\times$}\\
\bottomrule
\end{tabular*}
\end{table}

Across the 9,600 steps in \cref{tab:timing}, \gate triggers 3,063 full queries, skipping $1-3063/9600=68.09\%$ of full policy invocations.
Because predicted command disagreement triggers refreshes ahead of the $K{=}8$ horizon cap, \gate issues more queries than a fixed eight-step stride (1,200 queries) in exchange for closed-loop responsiveness (note also that the closed-loop rollouts in \mainfig{fig:qual} generate their own state-dependent query traces rather than replaying this fixed-clip profiling benchmark).
The $3.20\times$ speedup ($35.7375/11.1828$) reflects per-step policy computation latency rather than physical robot execution speed.
At matched query counts, \method + \gate (11.1828\,ms/step) also runs $1.07\times$ faster than \turbo + \gate (12.0134\,ms/step; cited as 12.01\,ms/step in \main{sec:main}) thanks to cached instruction encodings.

\begin{table}[t]
\centering
\small
\setlength{\tabcolsep}{3.2pt}
\caption{\textbf{Separate ablation-session timing, including open-loop fixed-interval K8.}
Same 9,600-step workload protocol, profiled in an independent retraining session from \cref{tab:timing}.
Speedups are normalized strictly against this session's dense \turbo baseline (27.5217\,ms/step) prior to two-decimal rounding (unrounded ratios: $27.5217/24.6954$, $27.5217/8.4088$, and $27.5217/3.3369$).
Because baseline runtime differs between sessions, latencies are compared strictly within each table.}
\label{tab:timing_ablation}
\begin{tabular*}{\linewidth}{@{\extracolsep{\fill}}lrrr@{}}
\toprule
\headrow
Configuration & ms/step & Queries & Speedup\\
\midrule
\turbo, dense & 27.52 & 9,600 & 1.00$\times$\\
\method, dense & 24.70 & 9,600 & 1.11$\times$\\
\method + \gate & 8.41 & 3,063 & 3.27$\times$\\
\method + fixed K8 & 3.34 & 1,200 & 8.25$\times$\\
\bottomrule
\end{tabular*}
\end{table}

\Cref{tab:timing_ablation} contrasts adaptive \gate against deterministic fixed-stride K8 within an independent ablation session.
Fixed K8 refreshes strictly every eight steps (1,200 queries, 3.3369\,ms/step, $27.5217/3.3369\approx 8.2477\rightarrow 8.25\times$), whereas \gate issues 3,063 event-triggered queries and takes 8.4088\,ms/step ($3.2730\rightarrow 3.27\times$), consistent with the $3.20\times$ relative gain in \cref{tab:timing}.

\subsection{RoboTwin Cross-Model Full-Query Comparison}
\label{app:crossmodel}

\paragraph{Shared-input protocol.}
To compare single-query inference cost across released \robotwin policies (\maintab{tab:crossmodel}, top), we extract Clean observations from \texttt{lift\_pot} and \texttt{handover\_block}, taking the 16 even-indexed frames of the first 32 steps per task.
After one warm-up pass, three timed passes yield $2\times 16\times 3=96$ full policy queries per model.
All models execute sequentially at batch size~1 on the same NVIDIA GeForce RTX 4090 with explicit CUDA synchronization before and after timing; GPU exclusivity is verified before and after each pass.
Identical RGB frames, robot states, and instructions are formatted to each model's official input interface while preserving its native action space (end-effector poses for X-VLA~\cite{zheng2025xvla}; joint positions for \turbo, \method, and $\pi_{0.5}$~\cite{pi05}).

\paragraph{Timing boundary and native deployment stacks.}
Measured latency covers native input preprocessing, vision/language/action forward passes, and CPU action output conversion (plus temporal ensembling on the \turbo/\method paths), excluding weight loading, video decoding, RPC, and physics simulation.
\method uses its episode-level BERT instruction cache whereas official \turbo recomputes text features per call; neither \texttt{torch.compile} nor CUDA Graphs is enabled for any model.
Each baseline runs in its released numerical configuration: BF16 backbone for \turbo/\method (with FP32 refinement in \method) on PyTorch 2.6.0+cu124; FP32 with 10 denoising steps for X-VLA and mixed BF16/FP32 with 10 denoising steps for $\pi_{0.5}$ on PyTorch 2.7.1+cu126.
These measurements therefore characterize end-to-end latency of each method's standard released deployment stack.

\begin{table*}[t]
\centering
\small
\setlength{\tabcolsep}{4pt}
\caption{\textbf{Two-task full-query latency breakdown on \robotwin.}
Latencies are mean ms per complete policy query over 96 timed calls ($48$ per task).
Queries/s denotes $1000/\text{Mean}$ (single-stream query throughput, not closed-loop control rate).
Speedup and time-saved percentages compare each baseline against \method using unrounded mean latencies prior to display rounding.
$\pi_{0.5}$ uses the \robotwin checkpoint released by Motus.}
\label{tab:full_query_details}
\begin{tabular*}{\textwidth}{@{\extracolsep{\fill}}lrrrrrrr@{}}
\toprule
\headrow
Method & Lift pot & Handover & Mean & Queries/s & $H$ & \method speedup & Time saved\\
\midrule
\turbo~\cite{xie2026turbovla} & 39.5913 & 29.3279 & 34.4596 & 29.02 & 50 & 1.2676$\times$ & 21.11\%\\
X-VLA~\cite{zheng2025xvla} & 114.7280 & 114.9355 & 114.8317 & 8.71 & 30 & 4.2239$\times$ & 76.33\%\\
$\pi_{0.5}$~\cite{pi05} & 215.9684 & 209.0681 & 212.5182 & 4.71 & 32 & 7.8172$\times$ & 87.21\%\\
\oursrow
\method & \textbf{26.9856} & \textbf{27.3863} & \textbf{27.1860} & \textbf{36.78} & 50 & 1.0000$\times$ & 0.00\%\\
\bottomrule
\end{tabular*}
\end{table*}

\paragraph{Checkpoint provenance and scope.}
X-VLA is evaluated from \texttt{2toINF/X-VLA-RoboTwin2} (commit {\footnotesize\path{a157c580cfe6f9f445614490f3bec1b2f9ef9f18}}), and $\pi_{0.5}$ from \texttt{motus-robotics/pi0.5\_robotwin2} (commit {\footnotesize\path{effc6e1a99bd4d0edf9447e8ba313def67649cfe}}).
Because \turbo's uncached text overhead varies with instruction length across tasks (\cref{tab:full_query_details}), the $1.27\times$ ($1.2676\times$) full-query speedup reflects this two-task shared-input workload and is not extrapolated to closed-loop control rates of X-VLA or $\pi_{0.5}$ under their own execution horizons $H$.

\subsection{Independent LIBERO Latency Measurements}
\label{app:libero_speed}

\begin{table*}[t]
\centering
\small
\setlength{\tabcolsep}{4pt}
\caption{\textbf{LIBERO-Object baseline-only full-query benchmark.}
Single shared-input GPU run (300 timed full queries per model, batch size~1); \method was not included in this session.
Static ms/step divides full-query latency by each method's configured query interval rather than measuring closed-loop reuse overhead.
DDVLA (local) uses 12 full decoding rounds.}
\label{tab:libero_baselines}
\begin{tabular*}{\textwidth}{@{\extracolsep{\fill}}lrrrr@{}}
\toprule
\headrow
Method & ms / full query & Query interval & Static ms / step & \turbo speedup\\
\midrule
\turbo~\cite{xie2026turbovla} & 28.5182 & 12 & 2.3765 & 1.0000$\times$\\
VLA-Adapter~\cite{wang2025vlaadapter} & 64.4910 & 8 & 8.0614 & 2.2614$\times$\\
OpenVLA-OFT~\cite{kim2025oft} & 110.1069 & 8 & 13.7634 & 3.8609$\times$\\
$\pi_{0.5}$~\cite{pi05} & 79.0831 & 5 & 15.8166 & 2.7731$\times$\\
DDVLA (local)~\cite{liang2025ddvla} & 873.7018 & 8 & 109.2127 & 30.6366$\times$\\
\bottomrule
\end{tabular*}
\end{table*}

\Cref{tab:libero_baselines} reports an independent LIBERO-Object~\cite{liu2023libero} query benchmark over 10 shared observations (300 timed full queries per model at batch size~1 on one exclusive GPU).
Because \method was not part of that baseline session, the final column reports speedups relative to \turbo, and the static amortized column simply divides query latency by each model's nominal execution stride.
Note that $\pi_{0.5}$ here runs in its official JAX implementation (79.0831\,ms/query), which is not interchangeable with the PyTorch \robotwin port in \cref{tab:full_query_details}.

\paragraph{Paired LIBERO measurement with \method.}
A separate paired experiment on LIBERO-Object profiles a shared 141-step trajectory across six repetitions (reporting the median) on one GPU, where all variants issue action queries every 12 control steps.
Under identical 12-step querying, \turbo requires 2.2082\,ms/step, \method requires 2.0983\,ms/step ($1.0524\times$), and \method with 24-step partial visual-feature reuse requires 1.9121\,ms/step ($1.1549\times$; note that this single-arm setting still decodes actions every 12 steps rather than running full-policy \gate).
Thus, on this paired LIBERO workload, \method achieves up to a $1.15\times$ control-step speedup over \turbo without cross-run ratio extrapolation.

\section{Development Diagnostics}
\label{app:development}

\begin{figure*}[t]
\centering
\includegraphics[width=\linewidth]{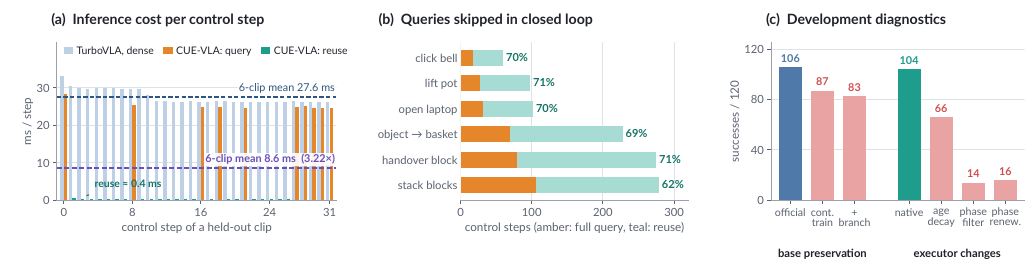}
\caption{\textbf{Historical profiling, closed-loop skip ratios, and development diagnostics.}
\textbf{(a)}~Per-step inference latency on an independent six-clip timing run (\texttt{stack\_blocks\_two} trace shown; six-clip mean drops from 27.6\,ms to 8.6\,ms, with reused steps taking ${\approx}0.4$\,ms), illustrating full-policy bypass distinct from the 50-task 11.18\,ms benchmark in \cref{tab:timing}.
\textbf{(b)}~Recorded full-query (amber) versus reuse (teal) proportions across the six closed-loop rollouts visualized in \mainfig{fig:qual} (62\%--71\% of control steps skipped).
\textbf{(c)}~120-scene development diagnostics motivating frozen-base preservation (\cref{tab:development_training}) and retention of the native temporal-ensembling operator (\cref{tab:development_runtime}).}
\label{fig:development}
\end{figure*}

The historical studies in this section document the empirical observations that motivated \method's architecture and training design.
All experiments in \cref{tab:development_training,tab:development_runtime} and \cref{fig:development}c use self-contained 120-scene development cohorts that predate our final 10,000-rollout, 50-task benchmark protocol; likewise, the early visual-cache and executor probes in \cref{tab:development_runtime} used an initial visual-feature interface prior to the final frozen-backbone adapter.
Consequently, comparisons are interpreted strictly within each matched block, and no success counts or latencies from these development studies are pooled with the main paper's results.

\subsection{Preserving the Base Policy and Jointly Adapting for Reuse}
\label{app:base}

\begin{table}[t]
\centering
\small
\setlength{\tabcolsep}{4pt}
\caption{\textbf{Development-stage training controls.}
Task completions out of 120 scenes.
Each horizontal block is an independent matched study and should be compared only within that block.}
\label{tab:development_training}
\vspace{-2mm}
\begin{tabular*}{\linewidth}{@{\extracolsep{\fill}}lcc@{}}
\toprule
\headrow
Configuration & Dense & Sparse\\
\midrule
\secrow{3}{Base preservation}
Unchanged official base & \textbf{106} & --\\
Continued-training shared core & 87\dn{19} & --\\
\quad + structured branch & 83\dn{23} & --\\
\midrule
\secrow{3}{Representation adaptation (historical features)}
Matched starting policy & 98 & \textbf{100}\\
Language-conditioned tokens & \textbf{101}\up{3} & 97\dn{3}\\
Layerwise teacher interaction & 99\up{1} & 99\dn{1}\\
\midrule
\secrow{3}{Early execution-loss study}
Dense execution supervision & 105 & \textbf{105}\\
Dense + sparse supervision & \textbf{106}\up{1} & 102\dn{3}\\
\bottomrule
\end{tabular*}
\vspace{-3mm}
\end{table}

\Cref{tab:development_training} and \cref{fig:development}c highlight three design lessons.
First, fine-tuning the shared base backbone on downstream clips degraded completion from 106/120 to 87/120, and attaching a structured branch on top of that shifting core dropped completion further to 83/120 (\cref{fig:development}c, left).
Because degradation originated in continued updates to the pretrained core itself, we froze the entire \turbo backbone, zero-initialized the residual output projection, and introduced bounded, regret-regularized corrections (\main{sec:refinement}).
On a subsequent 120-scene holdout, this conservative frozen-base formulation achieved 104/120 versus 103/120 for the unchanged base, establishing a stable foundation for 50-task scaling.

Second, representation changes that helped dense control did not automatically transfer to sparse reuse: adding language-conditioned tokens alone raised dense completions from 98 to 101 but reduced sparse completions from 100 to 97.
Third, introducing an early sparse-command loss without causal history and base-relative regularization gained one scene under dense control (106 vs.\ 105) while losing three under sparse control (102 vs.\ 105).
These findings motivated coupling explicit role binding, local state--command history, skipped-query replay, and base-relative regret regularization, whose individual contributions on the final system are isolated in \maintab{tab:ablations}.

% Declare the wide task figure early so it stays near the real-world section.
\begin{figure*}[t]
\centering
\includegraphics[width=\linewidth]{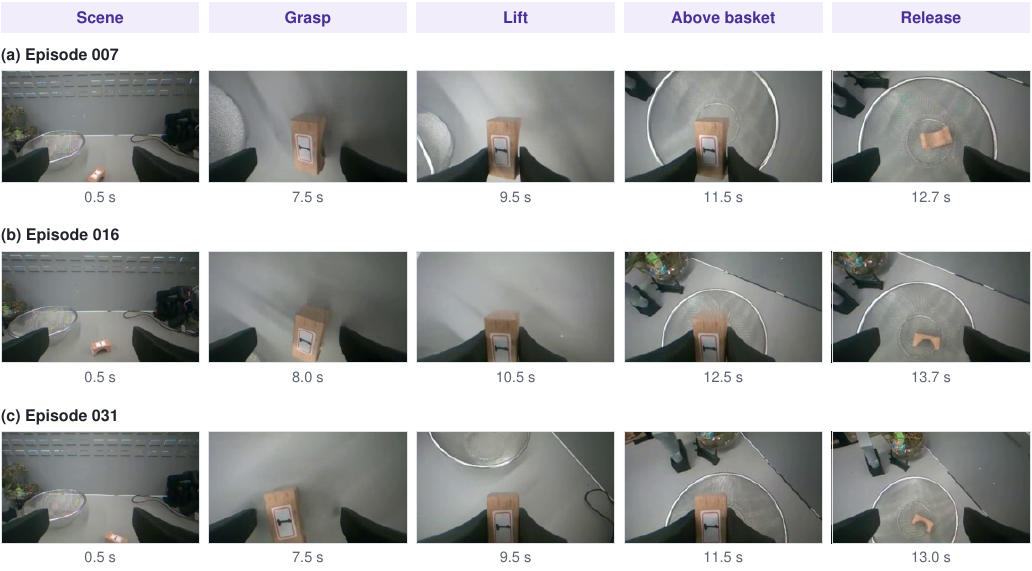}
\caption{\textbf{Real-world block-to-basket task on PiperX.}
Wrist-camera frames from three recorded demonstrations show the initial scene, grasping, lifting, positioning above the basket, and release.
Each row follows one episode from left to right; timestamps refer to the source video.}
\label{fig:realworld}
\end{figure*}

\subsection{From Partial Visual Caching to Full-Query Scheduling and Native Ensembling}
\label{app:executor}

\begin{table}[t]
\centering
\small
\setlength{\tabcolsep}{3.5pt}
\caption{\textbf{Coupling scheduling scope and temporal execution.}
Independent 120-scene historical studies.
Visual-cache latency is measured per policy invocation; query-budget latency is measured per control step, with total queries counted across 1,152 fixed steps.}
\label{tab:development_runtime}
\vspace{-2mm}
\begin{tabular*}{\linewidth}{@{\extracolsep{\fill}}lccc@{}}
\toprule
\headrow
Configuration & Success & Queries & ms\\
\midrule
\secrow{4}{Visual-cache study (per policy call)}
Fresh visual encoding & \textbf{79} & -- & 22.50\\
Periodic visual cache, K4 & 74 & -- & \textbf{14.59}\\
CNN gate + visual cache & 75 & -- & 21.64\\
\quad + correction & 75 & -- & 21.67\\
\midrule
\secrow{4}{Query-budget study (per control step)}
Event-triggered queries, K16 & \textbf{104} & \textbf{468} & \textbf{10.51}\\
Extended-lookahead budget & \textbf{104} & 495 & 11.12\\
\midrule
\secrow{4}{Executor fusion rule (development cohort)}
Native temporal ensemble & \textbf{104} & -- & --\\
Age decay & 66\dn{38} & -- & --\\
Gripper-phase filtering & 14\dn{90} & -- & --\\
Phase-based renewal & 16\dn{88} & -- & --\\
\bottomrule
\end{tabular*}
\vspace{-3mm}
\end{table}

\Cref{tab:development_runtime} and \cref{fig:development}a--c motivate two further architectural choices.
First, caching only visual features leaves non-trivial fusion, decoding, and gating overhead: in the visual-cache study of \cref{tab:development_runtime}, a CNN feature-cache gate recovered only one completion over periodic K4 visual caching (75 vs.\ 74) while increasing per-call latency from 14.59\,ms to 21.67\,ms (nearly matching fresh encoding at 22.50\,ms).
By contrast, bypassing the \emph{entire} image-conditioned policy and refiner on reused steps reduces per-step reuse latency to ${\approx}0.4$\,ms (\cref{fig:development}a) and skips 62\%--71\% of full queries across representative closed-loop manipulation tasks (\cref{fig:development}b; e.g., 18/60 queries on \texttt{click\_bell}, 28/98 on \texttt{lift\_pot}, 31/102 on \texttt{open\_laptop}, 70/228 on \texttt{place\_object\_basket}, 79/275 on \texttt{handover\_block}, and 106/279 on \texttt{stack\_blocks\_two}, matching \mainfig{fig:qual}).
Note that the early CNN visual-cache gate in \cref{tab:development_runtime} is unrelated to our thumbnail-and-bank execution-disagreement gate $g_\omega$ (\cref{app:neuralgate}).

Second, issuing a fresh query does not guarantee immediate control authority if its prediction is diluted by older cached chunks, yet heuristically altering the executor's fusion rule destabilizes pretrained dynamics.
In the query-budget probe, raising queries from 468 to 495 left task completions unchanged at 104/120, and a replay audit of 529 extra queries showed that newly added chunks received a median ensemble weight of only $0.067$.
However, hand-modifying the executor via age decay, gripper-phase filtering, or phase-based bank renewal severely degraded completions from 104/120 to 66, 14, and 16 (\cref{tab:development_runtime}, bottom; \cref{fig:development}c, right).
We therefore preserved the native cosine-weighted temporal executor (\maineq{eq:execution}) verbatim and trained the refined predictions directly through its dense and sparse ensemble outputs.

\section{Real-World Block-to-Basket Manipulation}
\label{app:realworld}

\paragraph{Platform and data.}
We extend the evaluation to tabletop manipulation on an AgileX PiperX robotic arm.
The task is to grasp a wooden block from the table, transport it to a basket, and release it inside.
We collect 100 real-world episodes, using 80 for training and reserving 20 for testing.
\Cref{fig:realworld} illustrates the physical setup and the key stages of the task.

\paragraph{Evaluation.}
We compare \method with $\pi_{0.5}$~\cite{pi05} on the 20 held-out test episodes.
A trial is successful when the robot grasps the block, transfers it to the basket, and leaves it inside after releasing the gripper.
We report task success and inference speedup relative to $\pi_{0.5}$.

\begin{table}[ht]
\centering
\small
\setlength{\tabcolsep}{4pt}
\caption{\textbf{Real-world results on PiperX.}
Success is measured over 20 test episodes per method; inference speedup is relative to $\pi_{0.5}$.}
\label{tab:realworld}
\begin{tabular*}{\linewidth}{@{\extracolsep{\fill}}lcc@{}}
\toprule
\headrow
Method & Success & Speedup\\
\midrule
$\pi_{0.5}$ & 80\% (16/20) & 1.00$\times$\\
\oursrow
\textbf{\method} & \textbf{95\% (19/20)} & \textbf{3.28$\times$}\\
\bottomrule
\end{tabular*}
\end{table}

\paragraph{Results.}
As shown in \cref{tab:realworld}, \method achieves 95\% success, compared with 80\% for $\pi_{0.5}$, improving completion by 15 percentage points.
At the same time, \method achieves a $3.28\times$ inference speedup over $\pi_{0.5}$.
These results complement the simulation benchmarks, demonstrating reliable physical manipulation with reduced inference cost.

\end{document}